\documentclass[11pt,a4paper]{article}
\IfFileExists{latexml.sty}{\usepackage{latexml}}{\newif\iflatexml\latexmlfalse}
\usepackage{float}
\iflatexml
  \input{style/forgis-colors}
  \usepackage{graphicx,ragged2e,hyperref}
  \newcommand{\ReportTitle}{}
  \newcommand{\ReportAuthors}{}
  \newcommand{\ReportAuthorNote}{}
  \newcommand{\ReportDate}{}
  \newcommand{\ReportContact}{}
  \newcommand{\ReportCodeURL}{}
  \newcommand{\ReportCodeLabel}{}
  \newcommand{\ReportDataURL}{}
  \newcommand{\ReportDataLabel}{}
\else
  \usepackage{style/forgis-report}
  \usepackage{tcolorbox}
\fi
\usepackage{ragged2e}
\usepackage{parskip}
\usepackage{booktabs,tabularx,array,amsmath,amssymb,mathtools,enumitem,graphicx,algorithm,algpseudocode}
\usepackage[round,authoryear]{natbib}
\usepackage{xltabular}
\usepackage[section,above]{placeins}
\usepackage{siunitx}
\usepackage{diagbox}
\iflatexml
  \renewcommand{\diagbox}[3][]{#2\,/\,#3}
  \newcommand{\oursbf}[1]{\textbf{#1}}
  \newcolumntype{Q}{l}
\else
  \newcolumntype{Q}{>{\raggedright\arraybackslash}p{8.4cm}}
\fi
\usepackage[capitalise,nameinlink]{cleveref}
\AtBeginEnvironment{table}{\setlength{\abovecaptionskip}{0pt}\setlength{\belowcaptionskip}{8pt}}
\AtBeginEnvironment{table*}{\setlength{\abovecaptionskip}{0pt}\setlength{\belowcaptionskip}{8pt}}
\AtBeginEnvironment{figure}{\setlength{\abovecaptionskip}{3pt}\setlength{\parskip}{0pt}}
\AtBeginEnvironment{figure*}{\setlength{\abovecaptionskip}{3pt}\setlength{\parskip}{0pt}}
\renewcommand{\ReportTitle}{Saturn: the frontier time-series foundation model for physical systems}
\renewcommand{\ReportAuthors}{
\mbox{Riccardo Maggioni}\quad
  \mbox{Pratik Jawahar}\quad
  \mbox{Jonas Petersen}\quad
   \mbox{Camilla Mazzoleni}\quad \mbox{Federico Martelli}
  }
\renewcommand{\ReportAuthorNote}{}
\renewcommand{\ReportDate}{December 9, 2026}
\renewcommand{\ReportContact}{\texttt{riccardo.maggioni@forgis.com}}
\renewcommand{\ReportCodeURL}{https://github.com/Forgis-Labs/Saturn}
\renewcommand{\ReportCodeLabel}{Forgis-Labs/Saturn}
\renewcommand{\ReportDataURL}{https://huggingface.co/spaces/Forgis/CAFE-leaderboard}
\renewcommand{\ReportDataLabel}{Forgis/CAFE}
\hypersetup{pdftitle={\ReportTitle},pdfauthor={Jonas Petersen, Pratik Jawahar, Riccardo Maggioni},
  pdfsubject={Forgis technical report}}
\hypersetup{linkcolor=ForgisText,citecolor=ForgisText}

\begin{document}
\iflatexml
  \title{\ReportTitle}
  \author{Riccardo Maggioni \and Pratik Jawahar \and Jonas Petersen \and Camilla Mazzoleni \and Federico Martelli}
  \date{\ReportDate}
  \maketitle
  \begin{abstract}
    \justifying
\setlength{\parindent}{0pt}
No source on Earth produces more data than factories, 10,000 times more than all daily YouTube uploads combined, recorded to answer three important questions from a physical system: which operational regime it is in, whether it is drifting from nominal operation, and whether an event is coming. Most time-series benchmarks score value forecasting, rewarding statistical extrapolation suited to finance, retail, and web traffic rather than capturing the real physical dynamics that govern manufacturing, robotics, and energy infrastructure. A few others cover these three questions, but always one at a time, never together.

The CAFE benchmark presented in this work closes this gap. Across sensor traces from 46 existing public datasets, a model's frozen representation is judged on how well it encodes the system dynamics needed to answer all three questions.

Existing time-series foundation models do not learn better state representation for physical systems with scale, as those trained on hundreds of billions of observations lose to others a fraction of their size on CAFE. They spend their capacity reproducing the raw waveform rather than the dynamics that generate it. Saturn is built to learn a compact yet complete representation of the physical system. In latent space, it predicts one time-stretched copy of a window from the other, given the stretch between them, so the representation must carry that information, which is how fast the machine is running, while a contrastive term prevents collapse. Pretrained solely on synthetic data, Saturn-10M and Saturn-20M take the two highest Elo ratings on CAFE with up to 30 times fewer parameters than leading forecasters, a first step toward one model for all physical systems.
  \end{abstract}
  \begin{center}
    Contact: \ReportContact\quad Code: \href{\ReportCodeURL}{\ReportCodeLabel}\quad Leaderboard: \href{\ReportDataURL}{\ReportDataLabel}
  \end{center}
\else
  \MakeForgisOpeningPage{\justifying
\setlength{\parindent}{0pt}
No source on Earth produces more data than factories, 10,000 times more than all daily YouTube uploads combined, recorded to answer three important questions from a physical system: which operational regime it is in, whether it is drifting from nominal operation, and whether an event is coming. Most time-series benchmarks score value forecasting, rewarding statistical extrapolation suited to finance, retail, and web traffic rather than capturing the real physical dynamics that govern manufacturing, robotics, and energy infrastructure. A few others cover these three questions, but always one at a time, never together.

The CAFE benchmark presented in this work closes this gap. Across sensor traces from 46 existing public datasets, a model's frozen representation is judged on how well it encodes the system dynamics needed to answer all three questions.

Existing time-series foundation models do not learn better state representation for physical systems with scale, as those trained on hundreds of billions of observations lose to others a fraction of their size on CAFE. They spend their capacity reproducing the raw waveform rather than the dynamics that generate it. Saturn is built to learn a compact yet complete representation of the physical system. In latent space, it predicts one time-stretched copy of a window from the other, given the stretch between them, so the representation must carry that information, which is how fast the machine is running, while a contrastive term prevents collapse. Pretrained solely on synthetic data, Saturn-10M and Saturn-20M take the two highest Elo ratings on CAFE with up to 30 times fewer parameters than leading forecasters, a first step toward one model for all physical systems.}
\fi
\begin{center}
    \includegraphics[width=0.9\linewidth]{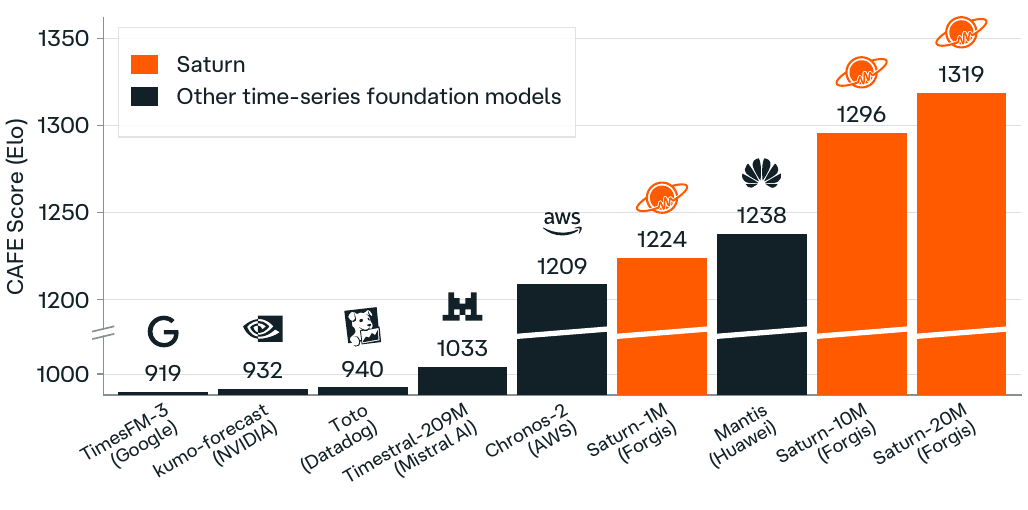}
\end{center}

\clearpage
\linespread{1.20}\selectfont
\setlength{\parskip}{0pt}%
\setlength{\parindent}{1.5em}%
\section{Introduction}\label{sec:intro}
\begin{figure} [h]
    \centering
    \includegraphics[width=1.0\linewidth]{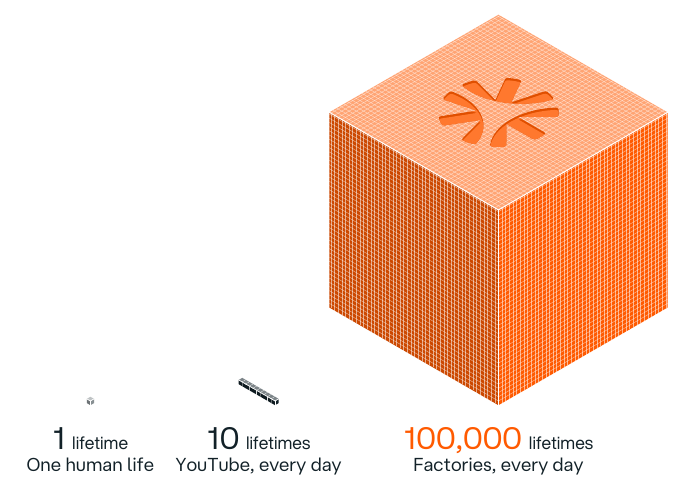}
    \caption{Daily scale of industrial sensor data by volume. Each unit cube represents one human lifetime of visual information.}
    \label{fig:factories}
\end{figure}

\newcommand{\TODO}[1]{\textcolor{red}{[TODO: #1]}}
\hspace*{1.5em} Physical systems, from machines, plants, grids and infrastructure are densely instrumented. Factories alone produce $\sim$100{,}000 human lifetimes\footnote{One human lifetime is the visual information a person takes in through the optic nerve over a life: about 1\,PB at 80 years, 16 waking hours a day and 1080p. YouTube receives about ten lifetimes a day.} of information a day, $\sim$10{,}000 times more than what is uploaded to YouTube every day (Figure \ref{fig:factories}).

Yet the time series these systems produce are fundamentally different from the
non-physical series that dominate standard forecasting benchmarks. Non-physical systems such as
finance, retail demand, and web traffic reflect aggregate human and digital activity,
where the useful signal lies primarily in statistical regularities such as trends,
calendar cycles, and correlations within the series itself. Value-forecasting models are
well suited to those domains because extrapolating statistical patterns in the signal is
often enough. Physical systems are different. Their sensor recordings are partial
readouts of real underlying dynamics governed by inertia, heat, mechanical coupling, and
feedback. Operating and optimizing a physical asset therefore requires recovering those
governing dynamics rather than modeling surface statistics alone. Physical domains, like the three
illustrated, explain why.

In \textbf{manufacturing}, a production line is a coupled dynamical system where machines are bound by a physical link, the material they transform into the finished product or at least the shared utilities they all draw on, so throughput, quality and energy are functions of the line and of each single machine. Governing these functions starts with recognizing what each machine and the line are doing at every moment. That means telling production from idle time, good output from scrap, and one fault type from another, each calling for a different action. When the line leaves normal operation, knowing that something is wrong is not enough. What matters is the exact moment a process began to drift and the machine it started on, letting engineers trace the fault back to the event that triggered it, while the shape of the drift reveals the nature of the problem. Locating a fault after the fact leaves the damage done, so the real gain is seeing it before it happens. A stoppage, a drop in quality, or an energy spike can only be caught in time by reading the condition of the machine as a whole, since no single sensor announces it.

In \textbf{robotics}, humanoids and industrial arms balance, move, and manipulate objects through continuous proprioception, reading joint torques, velocities, and contact forces in real time. Controllers must recognize the active phase, from reaching and grasping to placing, and confirm whether a grasp held. When a joint slips or hits an obstacle, safe recovery requires knowing the exact moment the trajectory went off nominal. Reliable autonomy also means anticipating an imminent slip, fall, or actuator overload before it happens.

In \textbf{energy infrastructure}, grids and generation assets are monitored through continuous voltage, current, and frequency measurements. Operating the physical assets means knowing whether a network is running normally, congested, or islanded, and whether turbines or batteries are charging, curtailed, or under stress. When a transformer degrades or a line fault occurs, pinpointing the start and shape of the disturbance reveals which asset failed. Preventing wide-area blackouts depends on catching early signs of instability, such as frequency swings or voltage sags, before protective relays trip and trigger a cascade.\par

Across these three domains, as across every physical system, the same three problems keep returning:
\begin{enumerate}
    \item \textbf{Classification of state (C):} what is the system doing, and in what condition? A recorded time-window is mapped to one of a
set of discrete possible conditions, such as an operating regime, a load level or a fault type.
    \item \textbf{Anomaly identification (A):}  is the system departing from nominal operation, and when? A window is scored by how far
it lies from the behavior of the same system when it runs normally. We distinguish anomaly identification from anomaly detection with the added question of when the anomaly occurs, if it does, as opposed to just a binary answer.
    \item \textbf{Forecasting of events (FE):} is a critical event likely to occur within a future horizon? From a given recording up to time $t$, the probability of an event happening at a future step $t+\Delta t$,
$p(\text{Event}_{t + \Delta t})$ is estimated. Events are defined as a set of possibilities such as a trip or a failure, occurs within the horizon $\Delta t$.
\end{enumerate}

\begin{figure}[H]
  \centering
      \includegraphics[width=\textwidth]{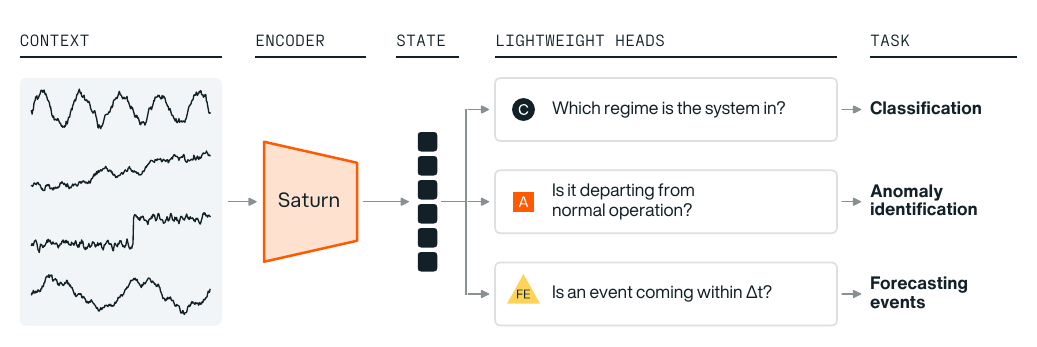}
  \caption{}
  \label{fig:state-hypothesis}
\end{figure}

Today, these three questions are always evaluated in isolation, and rarely on real
physical systems. Many standard time-series benchmarks have little to do with physical
dynamics, drawing heavily on finance, web traffic, or even 2D image outlines converted
into 1D curves. Even when a benchmark includes real physical recordings, it tests only
one of these questions at a time, never all three together. Worse, it allows full
fine-tuning, bespoke feature combinations, and heavy task-specific pipelines around the
model, so leaderboard gains often reflect feature engineering tailored to the benchmark
rather than what the model itself understands. We instead propose the \emph{state
hypothesis} (Figure~\ref{fig:state-hypothesis}), that a foundation model for physical
systems should map any recording into one compact yet complete representation of the
underlying state, from which lightweight heads answer C, A, and FE directly.

CAFE (Section~\ref{sec:cafe}) is the first open benchmark built to test this hypothesis,
unifying all three questions under one protocol across real sensor traces from six
families of physical systems. It removes task-specific scaffolding by freezing each
encoder and judging how easily simple heads can read all three answers straight out of
one representation.

\begin{figure}
    \centering
    \includegraphics[width=1.0\linewidth]{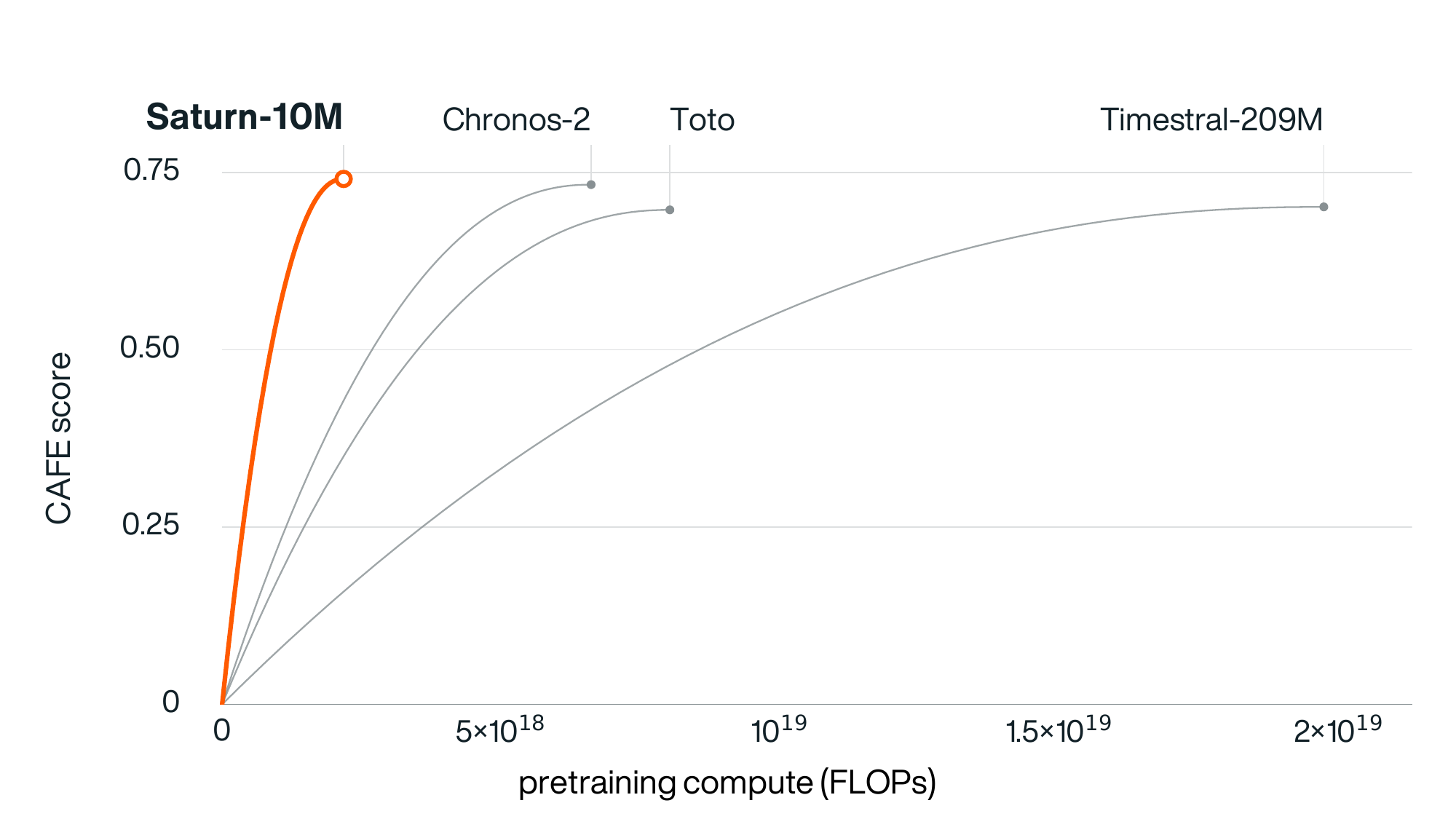}
    \caption{Saturn-10M scores higher on CAFE with a third of the compute of Chronos-2 and a ninth of Timestral-209M's. Compute is estimated.}
    \label{fig:capacity}
\end{figure}

Evaluated across 13 frontier public time-series foundation models (TSFMs), CAFE reveals
that existing models do not gain better representations with scale. Models trained on
hundreds of billions of real observations lose to others a fraction of their size
(Section~\ref{sec:results-released}). The reason is what they were trained on and
benchmarked to do. Most leading TSFMs~\citep{ansari_chronos_2024, das_decoder-only_2024,
woo_unified_2024, cohen_toto_2025, ansari_chronos-2_2025} adopted the next-token recipe
of language models~\citep{brown_language_2020} and focus on value forecasting. As noted above, value forecasting works well on non-physical series where extrapolating
statistical patterns is enough, but in physical systems it does not strongly enforce
recovering the underlying dynamics. Trained to predict raw
signals, these models spend their capacity reproducing the waveform rather than the
dynamics that generate it (Figure \ref{fig:capacity}. CAFE is the first unified benchmark for physical systems, and existing time-series forecasting models consistently underperform on it.
We introduce Saturn, a family of foundation models for physical systems (1M to 20M
parameters) that sets a new frontier on CAFE. Saturn-10M and Saturn-20M achieve the two
highest CAFE scores (the average of the individual C, A, and FE scores defined in
Section~\ref{sec:cafe}) and Elo ratings overall with up to 30 times fewer parameters than
leading forecasters, while Saturn-1M matches or beats forecasters over 100 times larger
(Section~\ref{sec:results-released}). Saturn achieves this by pairing a state-focused
objective with a physics-grounded synthetic data generator. Rather than reconstructing
raw values, Saturn is a joint-embedding predictive architecture
(JEPA)~\citep{lecun2022path} operating in latent space. Given two time-stretched views of
a window and the stretch between them, its predictor maps one representation to the
other, forcing speed and timing into the representation while a contrastive term prevents
collapse. Saturn is pretrained exclusively on our physical system generator, which
simulates realistic coupled dynamics, operating regimes, local departures, and emerging
failures that public real-world corpora rarely contain, enabling it to transfer directly
to real physical systems without ever seeing a single real recording.

Focusing on state representation instead of value forecasting opens a broader direction
for physical AI. Every gain in the representation automatically lifts performance across
all tasks built on top of it, from classification and anomaly identification to event
forecasting, without re-engineering a model for each new asset. The same representation
also opens the door to what comes next. It enables in-context learning on unseen machines
and sensor setups from only a few examples, and it supplies the internal state that
action-conditioned world models~\citep{ha_recurrent_2018, lecun2022path} need to predict
the effect of interventions, plan ahead, and close the loop toward autonomy. By pairing a
unified representation benchmark (CAFE) with a state-first encoder (Saturn), this work lays
the first layer of that stack for physical systems.

\subsection{Contributions}
\label{sec:contributions}

\begin{enumerate}
  \item \textbf{CAFE}, an open benchmark for evaluating the latent representations of physical systems, produced by TSFMs. It comprises 46 public datasets: 19 for classification, 12 for anomaly identification, and 15 for event forecasting.
  \item \textbf{Saturn, a family of foundation models for physical systems pretrained solely on synthetic data.} Time-series JEPAs from 1M to 20M parameters, trained by latent warp prediction as well as a contrastive objective. Saturn-1M, Saturn-10M and Saturn-20M form the frontier of CAFE score against parameters (Figure~\ref{fig:results-pareto}), and Saturn-20M scores above the best competing models Mantis and Chronos-2 with 5.7 times fewer parameters than the latter.
\end{enumerate}
\FloatBarrier

\section{Background and related work}\label{sec:related}
\providecommand{\chk}{\textsuperscript{\textcolor{red}{?}}}
\providecommand{\yes}{\checkmark}
\providecommand{\no}{--}
\makeatletter
\@ifundefined{definition}{\newtheorem{definition}{Definition}}{}
\makeatother

\subsection{The state of a system answers regime, normality and upcoming events}
\label{sec:related-state}

The notion of state is older than machine learning. Control theory defines it as the
smallest summary of the past that determines the future~\citep{kalman_new_1960,
ljung_system_1999}. Hidden Markov and switching models add a discrete
regime~\citep{rabiner_tutorial_1989, hamilton_new_1989}, predictive state representations
define state by the predictions it supports~\citep{littman_predictive_2001}, Koopman
methods learn coordinates in which nonlinear dynamics evolve
linearly~\citep{koopman_hamiltonian_1931, lusch_deep_2018, brunton_koopman_2016}, and
world models make a learned state the substrate of planning and
control~\citep{ha_recurrent_2018, hafner_mastering_2025, lecun2022path}. Across all of
these traditions, the state is what predicts future signals.

Operating a physical system demands more than extrapolating the next values. A useful
system state must also identify the active operating condition, catch departures from
normal behavior, and anticipate critical failures even before they alter the immediate
signal~\citep{jardine_review_2006, lei_machinery_2018}. Formally, for an event indicator
$y_s \in \{0,1\}$ and a horizon $\Delta t$, event forecasting estimates the probability
that an event is under way at time $t + \Delta t$ given the recording up to $t$,
\begin{equation}
  p(\text{Event}_{t + \Delta t}) \;=\; \Pr\bigl(y_{t+\Delta t} = 1 \mid X_{\le t},\, \Delta t\bigr).
  \label{eq:event}
\end{equation}
This leads directly to our definition of physical system state.

\begin{definition}[State of a physical system]
\label{def:state}
Let $X_{\le t}$ be a recording of a physical system up to time $t$. Its \emph{state}
$s_t$ is the information in $X_{\le t}$ that answers the C, A, and FE questions defined
in Section~\ref{sec:intro}.
\end{definition}

In control-theoretic terms, FE is the predictive state restricted to the discrete events
operators care about, while C and A capture the operating condition and departures from
normal behavior needed to act on it. Prior work has solved these three tasks in
isolation. Classical pipelines build a separate model for each, pairing engineered
features for regime classification, forecast residuals for anomaly
detection~\citep{malhotra_lstm-based_2016, hundman_2018}, and regressed remaining useful
life for failures~\citep{saxena_damage_2008}. Deep networks likewise learn each task from
raw signals one at a time~\citep{zhao_deep_2019, fink_potential_2020}, rather than
recovering a single shared state that serves all three.

\subsection{No pretraining objective so far predicts across a parametrized transformation}
\label{sec:related-taxonomy}

Every self-supervised objective predicts a \emph{target} from a \emph{context}. Two choices define the objective: the space in which the target lives, input or representation, and the relation between context and target: a shift in time, a mask, an augmented view, or a parametrized transformation. Table~\ref{tab:related-taxonomy} positions the existing literature within this grid.

\begin{table}[t]
  \centering
  \small
  \caption{Pretraining objectives for time series, by relation between context and target and by target space.}
  \label{tab:related-taxonomy}
  \providecommand{\cellstackl}[1]{{\renewcommand{\arraystretch}{1}\begin{tabular}[c]{@{}l@{}}#1\end{tabular}}}
  \setlength{\aboverulesep}{0pt}\setlength{\belowrulesep}{0pt}\renewcommand{\arraystretch}{1.35}
  \begin{tabularx}{\linewidth}{@{}l|ll@{}}
    \toprule
        \diagbox[width=13em,height=3.2em,leftsep=0pt,rightsep=2pt]{Relation}{Target space} & Input & Representation \\
    \midrule
    Time shift                  & Chronos, TimesFM, Moirai, Toto & LaT-PFN \\
    \midrule
    Mask                        & MOMENT                         & TS-JEPA \\
    \midrule
    Augmented view              & TSDiff, TimeDiT                & TS2Vec, TF-C, MantisV2, NuTime \\
    \midrule
    \cellstackl{Parametrised\\transformation} & ---          & \textbf{Saturn} \\
    \bottomrule
  \end{tabularx}
\end{table}

\begin{figure}
    \centering
    \includegraphics[width=0.75\linewidth]{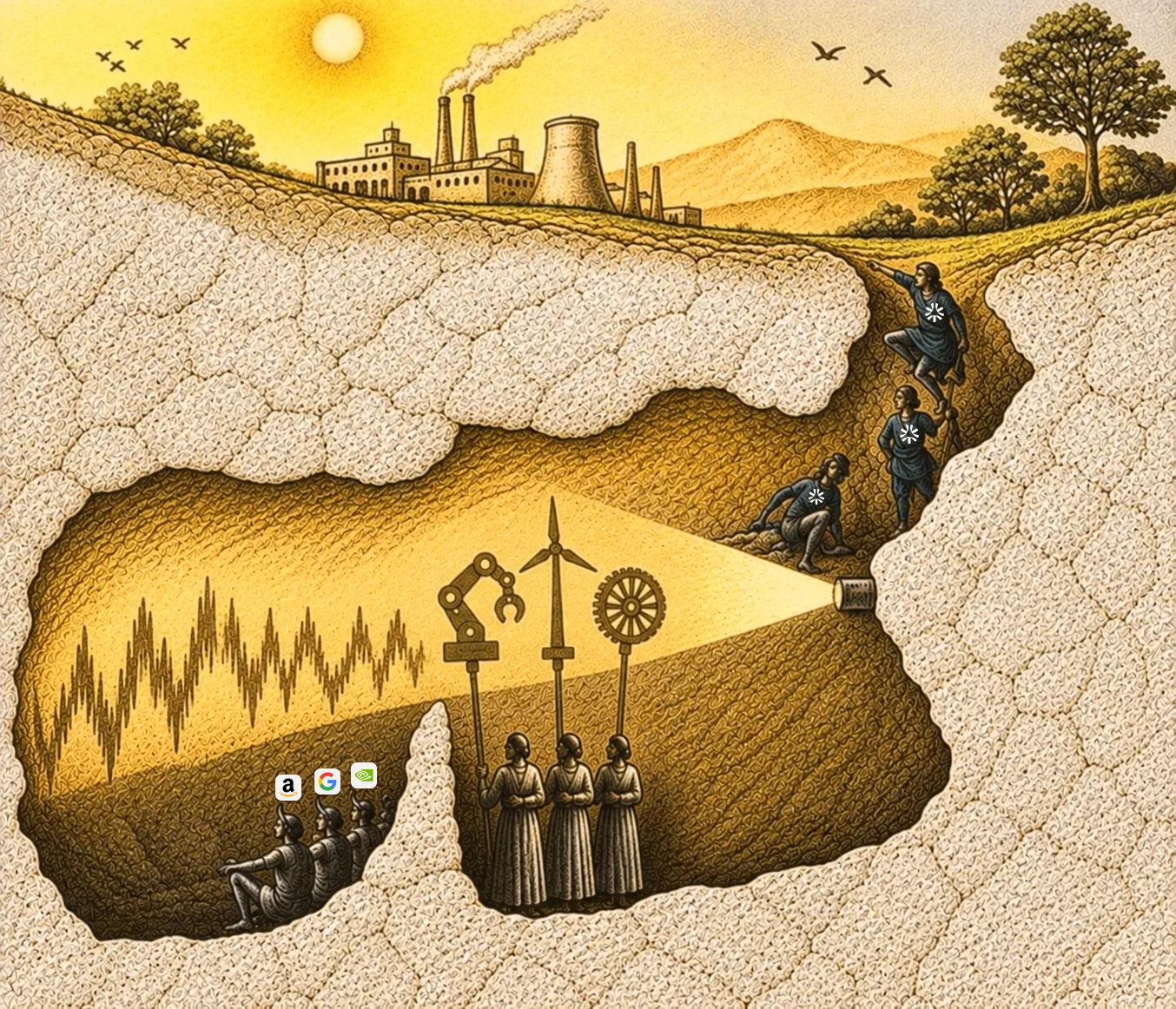}
    \caption{Value forecasting predicts the next projected sensor readings on the wall, whereas state representation infers the physical system casting them}
    \label{fig:plato-cave}
\end{figure}

\paragraph{Reconstruction-based time shift forecasters.}
Pretrained forecasters established time series as a foundation-model domain by adapting
autoregressive and masked language modeling to future signal prediction. Early work
either quantized values into discrete tokens for language-model backbones, as in
Chronos~\citep{ansari_chronos_2024}, or trained patched continuous-value transformers and
state-space architectures to output point or probabilistic quantile forecasts across
diverse corpora, as in TimesFM~\citep{das_decoder-only_2024},
Moirai~\citep{woo_unified_2024}, Lag-Llama~\citep{rasul_lag-llama_2024},
TimeGPT~\citep{garza_timegpt-1_2023}, Timer~\citep{liu_timer_2024},
Toto~\citep{cohen_toto_2025}, Sundial~\citep{liu_sundial_2025}, and
TiRex~\citep{auer_tirex_2025}. More recent models extend this recipe to multivariate
cross-channel attention, covariates, and large synthetic-real mixtures, including
Chronos-2~\citep{ansari_chronos-2_2025} and Timestral~\citep{mistral_timestral_2026}. Although the objective mirrors next-token prediction in language, continuous sensor
series have a different information structure. Text tokens are already compact semantic
abstractions, whereas sensor readings are dominated by local autocorrelation, periodic
cycles, and stochastic measurement noise, which helps explain why simple linear models
remain competitive on standard long-horizon benchmarks~\citep{zeng_are_2023}. Because a
forecasting loss penalizes only errors in future signal values, it trains a model to
predict the shadows on the wall rather than the physical object casting them
(Figure~\ref{fig:plato-cave}). It rewards recovering latent state only insofar as that
state visibly shifts upcoming amplitudes, offering no explicit pressure to separate
operating regimes (C), localize subtle departures from nominal dynamics (A), or preserve
faint precursors of rare events (FE).

\paragraph{Reconstruction-based masked value predictors.}
MOMENT reconstructs masked patches \citep{goswami_moment_2024}, following masked language and image modelling \citep{devlin_bert_2019, he_masked_2022}. Reconstruction must account for every detail of the input, including noise that carries no state, which results in wasted compute that does not help with answering the C, A, FE questions. The reconstructed noise also carries the added risk of degrading the learned useful representations, and mitigating this requires a more complex task head than say a linear probe.

\paragraph{Augmentation-invariance predictors in representation space.}
Contrastive methods make the representations of two views of a sample agree and push apart those of other samples, as SimCLR \citep{chen_simple_2020} do. Non-contrastive methods drop the other samples and avoid collapse in another way: BYOL predicts the output of a slowly moving copy of its own network \citep{grill_bootstrap_2020}, and VICReg keeps the variance of every dimension up and decorrelates the dimensions \citep{bardes_vicreg_2022}. In time series, TS-TCC contrasts two augmented views \citep{eldele_time-series_2021}, TS2Vec contrasts representations at several time scales \citep{yue_ts2vec_2022}, and TF-C makes a time view and a frequency view agree \citep{zhang_self-supervised_2022}; NuTime and MantisV2 carry the approach to foundation scale \citep{lin_nutime_2024, feofanov_mantisv2_2026}. An invariance objective keeps what the augmentations preserve and discards what they change \citep{tian_what_2020, xiao_what_2021}. For a physical system the choice is consequential: an augmentation that rescales time also removes the speed of the machine, which is often its regime.

\paragraph{Joint-embedding predictors in representation space.}
Joint-embedding predictive architectures (JEPAs) predict the representation of a target from that of its context \citep{lecun2022path}, which frees the encoder to discard details that are not useful for producing optimal representations of the inputs. I-JEPA and V-JEPA showed that this yields strong frozen features for images and video \citep{assran_self-supervised_2023, bardes_revisiting_2024}, and V-JEPA~2 conditioned the predictor on actions to plan with a robot \citep{assran_v-jepa_2025}. Latent prediction can collapse to a trivial constant; JEPAs prevent it with a moving-average target or a stop-gradient pathway, whose dynamics are subtly different from the primary input pathway \citep{tian_understanding_2021, jing_understanding_2022}, and recent work replaces both with a distributional regulariser \citep{balestriero_lejepa_2025}, that explicitly penalizes representation collapse. First applications of JEPA to time series predict masked or future segments in latent space, as in LaT-PFN~\citep{verdenius_lat-pfn_2024} and TS-JEPA~\citep{ennadir_joint_2025}.

\paragraph{Parametrized transformation predictors in representation space.}
This approach conditions the predictor on a known transformation of the input, so the representation, given the transformation parameters, must keep what the transformation changes for the prediction to succeed. In vision-models this role is played by actions \citep{assran_v-jepa_2025}. For a physical system, one natural transformation is a time warp, the change a machine's signals undergo when its speed or load changes, or alternatively the invariance in the system state when a different sensor is used for observations at different sampling frequencies. \\

\noindent In short, each existing pretraining paradigm carries a structural drawback for physical systems.
Reconstruction-based objectives spend model capacity predicting raw waveforms and measurement noise that carry no
information about system state. Augmentation-invariance methods learn compact latent features, but discard whatever
their augmentations alter, including timing and speed, which often define a machine's regime. Standard JEPAs avoid
both traps by predicting in representation space, yet rely on moving-average targets and stop-gradients whose
training dynamics can be brittle. Guided by the state hypothesis (Section~\ref{sec:intro}), Saturn combines a
time-warp-conditioned latent predictor with a contrastive regularizer on a separate projection, with no raw-signal
reconstruction objective: the predictor forces timing and dynamics into the representation, while the contrastive
term prevents collapse without a moving-average target. To our best knowledge, Saturn is the first TSFM for
physical systems in this space. We detail the architecture and pretraining objective in Section~\ref{sec:saturn}.

\subsection{Real corpora carry no labels of state, and synthetic ones trade realism for control}
\label{sec:related-data}

Real corpora have grown to hundreds of billions of observations \citep{woo_unified_2024, goswami_moment_2024, cohen_toto_2025}, but they are dominated by domains that are easy to publish, such as retail, traffic, weather and web metrics, and they carry no labels of state. Synthetic data trades realism for control. Prior-data fitted networks learn inference from samples of a prior \citep{muller_transformers_2024}; TabPFN \citep{hollmann_tabpfn_2023, hollmann_accurate_2025} and ForecastPFN \citep{dooley_forecastpfn_2023} showed that such priors can rival training on real data. In time series, KernelSynth draws series from Gaussian-process kernels \citep{ansari_chronos_2024}, CauKer composes kernels through causal graphs \citep{xie_cauker_2026}, and Timestral pretrains on synthetic series before post-training on real data \citep{mistral_timestral_2026}. Robotics reached the same conclusion through domain randomisation: a policy trained across enough randomised simulators transfers to the physical world \citep{tobin_domain_2017, openai_solving_2019}. None of them couples channels through mechanisms with state, and none labels the regimes, faults and events of Definition~\ref{def:state}.

\subsection{Time-series benchmarks score one use at a time, not one frozen representation}
\label{sec:related-eval}

Language and vision domains settled the usefulness of learned representations with multi-task evaluation suites. Linear probes \citep{alain_understanding_2017}, SentEval \citep{conneau_senteval_2018}, the linear-evaluation track of VTAB \citep{zhai_large-scale_2019}, and MTEB \citep{muennighoff_mteb_2023} each fix one representation and score it across many tasks with lightweight heads, complementing fine-tuning suites such as GLUE \citep{wang_glue_2019}. Time-series benchmarks instead score one use at a time and leave the model free to change between uses (Table~\ref{tab:related-benchmarks}): classification on UCR and UEA \citep{dau_ucr_2019, bagnall_uea_2018}, anomaly identification on NAB, TSB-UAD and TSB-AD \citep{lavin_evaluating_2015, paparrizos_tsb-uad_2022, liu_elephant_2024}, forecasting on Monash, GIFT-Eval and fev-bench \citep{godahewa_monash_2021, aksu_gift-eval_2024, shchur_fev-bench_2026}, and prognostics on C-MAPSS \citep{saxena_damage_2008}. Event forecasting has no benchmark of its own, and on the most used anomaly benchmarks, a single line of code rivals published detectors \citep{wu2022flawed}.

\begin{table}[t]
  \centering
  \small
  \caption{Benchmarks by what they score: classification (C), anomaly identification (A), event forecasting (FE), value forecasting (F), and whether one frozen representation is scored across tasks.}
  \label{tab:related-benchmarks}
  \begin{tabularx}{\linewidth}{@{}Q ccccc@{}}
    \toprule
    Benchmark & C & A & FE & F & \begin{tabular}[b]{@{}c@{}}One frozen\\representation\end{tabular} \\
    \midrule
    UCR, UEA \citep{dau_ucr_2019, bagnall_uea_2018}                         & \yes & \no  & \no  & \no  & \no \\
    NAB, TSB-UAD, TSB-AD \citep{lavin_evaluating_2015, paparrizos_tsb-uad_2022, liu_elephant_2024} & \no & \yes & \no & \no & \no \\
    C-MAPSS \citep{saxena_damage_2008}                                     & \no  & \no  & RUL  & \no  & \no \\
    Monash, GIFT-Eval, fev-bench \citep{godahewa_monash_2021, aksu_gift-eval_2024, shchur_fev-bench_2026} & \no & \no & \no & \yes & \no \\
    \midrule
    CAFE (ours, Section~\ref{sec:cafe})                                  & \yes & \yes & \yes & \no  & \yes \\
    \bottomrule
  \end{tabularx}
\end{table}

\section{CAFE}\label{sec:cafe}
\begin{figure}[t]
  \centering
  \includegraphics[width=\linewidth]{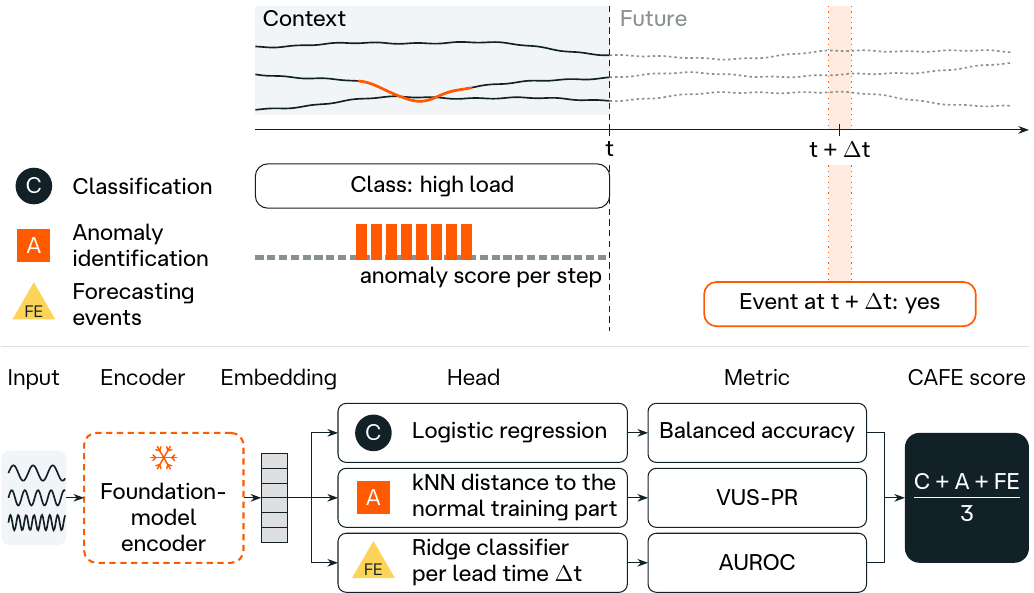}
  \caption{CAFE sets three tasks on one recording, the context up to time $t$. Classification (C) gives the whole context one
    label, anomaly identification (A) scores every timestep, and forecasting events (FE) gives the probability that an event is
    under way at $t+\Delta t$. The encoder, in orange, is what CAFE evaluates: it stays frozen, and on each task the same kind of
    small head is fitted to the embeddings of every model. The CAFE score is the mean of the three metrics.}
  \label{fig:cafe-overview}
\end{figure}

Understanding a physical system from its recordings comes down to three tasks: recognising the state it is in, finding
when it behaved abnormally, and forecasting whether an event will be under way a given time ahead. CAFE (Classification, Anomaly identification, Forecasting Events) tests how well the frozen
latent representation of a time-series foundation model supports them, on recordings of inanimate physical systems in six domains:
energy systems, earth and climate, robotics, transport and aerospace, industrial processes and electronics.
\autoref{fig:cafe-overview} shows the three tasks, classification (C), anomaly identification (A) and forecasting events (FE),
on one recording, with the head and the metric for each.

Existing benchmarks measure one task at a time: classification on the UCR and UEA archives
\citep{dau_ucr_2019,bagnall_uea_2018}, anomaly identification on TSB-AD \citep{liu_elephant_2024}, and forecasting of values on
GIFT-Eval and fev-bench \citep{aksu_gift-eval_2024,shchur_fev-bench_2026}. CAFE scores one checkpoint on all three under one
protocol. The new task is the third: CAFE forecasts whether an event will be under way at a given horizon, not the future values themselves. The rest reuses existing practice: seven of the 19 C datasets come from UCR and UEA, A is scored with VUS-PR, the metric TSB-AD recommends
\citep{paparrizos_vus_2022}, and C fits a classifier on frozen embeddings, as the evaluations of MOMENT, Mantis and NuTime do
\citep{goswami_moment_2024,feofanov_mantis_2026,lin_nutime_2024}. The C and A datasets come from public archives and
repositories, except one C dataset (aursad095, from FactoryNet) that we assembled.
Because ready-made event-forecasting benchmarks are scarce, we constructed 14 of the 15 FE datasets from public raw sensor recordings by extracting observed physical event onsets, either from the original event logs or from physical threshold crossings on measured system variables (such as battery cut-offs, bearing overheats, or mechanical slips).

\subsection{Dataset admission rules}
\label{sec:cafe-admission}

\begin{figure}[t]
  \centering
  \includegraphics[width=\linewidth]{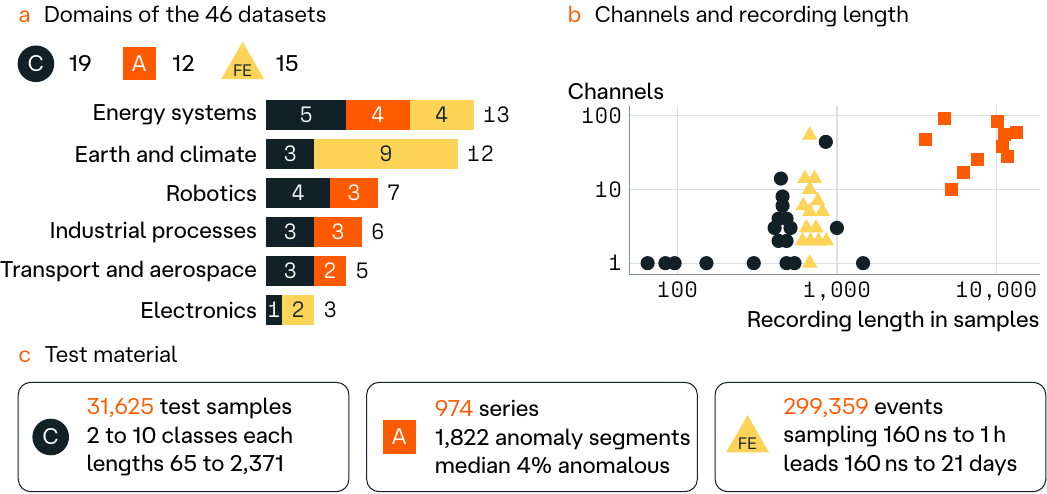}
  \caption{The 46 datasets span six physical domains, from energy systems to electronics, with 1 to 91 channels, and their test sets hold 31{,}625 samples (C), 1{,}822 anomaly segments (A) and 299{,}359 events (FE). (a) Datasets per domain. (b) Channels against recording length, using the
    median series length for A and the 512-sample context for FE, with equal points set slightly apart and two A datasets of
    unknown size left out. (c) The test material.}
  \label{fig:cafe-datasets-overview}
\end{figure}

A dataset is admitted into CAFE when it is open, records a physical system with a label observed in that system, holds enough test
material and comes from a distinct data-collection source; A and FE add rules against shortcuts such as elapsed time. Of 399,
187 and 287 candidates for C, A and FE, from UCR and UEA, TSB-AD and open repositories, 19, 12 and 15 were admitted
(\autoref{fig:cafe-datasets-overview}). Each metric is rescaled so that chance scores 50 and a perfect answer
100. A task score is the mean over its datasets, and the CAFE score is the mean of the three task scores.

\subsection{Every model becomes a frozen encoder by the same rules}
\label{sec:cafe-tasks}

Only foundation models used as frozen encoders are ranked, 16 in all. Three of them are ours, set in bold in the tables:
Saturn-1M, Saturn-10M and Saturn-20M.
The other 13 are Mantis~\citep{feofanov_mantis_2026}, Chronos-2~\citep{ansari_chronos-2_2025}, NuTime~\citep{lin_nutime_2024},
TiRex-2~\citep{podest_tirex-2_2026}, t0~\citep{meyer_t0_2026}, kumo-forecast~\citep{nvidia_kumo_2026},
Toto-Open-Base-1.0~\citep{cohen_toto_2025}, TimesFM-2.5-200M~\citep{das_decoder-only_2024,google_timesfm25_2025}, TimesFM-3~\citep{jain_timesfm3_2026}, and the four sizes of
Timestral~\citep{mistral_timestral_2026}.

CAFE scores every model frozen. Before a head sees an embedding, every model goes through the same four
steps, described below: input, channels, readout and standardisation. Each task then has one kind of head, fitted in the same way to the embeddings of every model.
\autoref{tab:cafe-encoders} shows what the four steps give for each model.

\begin{table}[t]
  \centering\small
  \caption{The 16 ranked models span 0.97M to 341M parameters, and 13 of them read from an inner block. Cross-channel: whether the model mixes information across channels
    (yes) or encodes each channel on its own (no). Type: encoder, decoder, patch transformer (Timestral) or xLSTM (TiRex-2); blocks: its depth. C input: what a classification recording longer than 512 samples
    becomes (block avg.: block-averaged to 512 samples; last: the most recent samples, up to the model's context; whole: the whole
    recording); on A and FE
    every model gets the same input. Readouts: how many of the four readouts of \autoref{fig:cafe-readouts} the model offers; chosen: the one the rule picked. Width: columns per channel of the chosen readout, and after the
    projection on C and FE where it applies.}
  \label{tab:cafe-encoders}
  \setlength{\tabcolsep}{3.5pt}
  \begin{tabular*}{\linewidth}{@{\extracolsep{\fill}}l r l r c l c l r@{}}
    \toprule
    model & params & type & blocks & \begin{tabular}[b]{@{}c@{}}cross-\\channel\end{tabular} & C input & readouts & chosen & width \\
    \midrule
    Mantis & 8.1M & encoder & 6 & no & block avg. & 4 & quarter & 256 \\
    NuTime & 2.4M & encoder & 6 & no & block avg. & 1 & native & 128 \\
    Chronos-2 & 119.5M & encoder & 12 & yes & last 8{,}192 & 4 & middle & 768\,$\to$\,256 \\
    TiRex-2 & 82.5M & xLSTM & 12 & yes & last 2{,}048 & 4 & middle & 512\,$\to$\,256 \\
    t0 & 255.6M & decoder & 24 & yes & whole & 3 & quarter & 1{,}024\,$\to$\,256 \\
    kumo-forecast & 341.2M & encoder & 24 & no & block avg. & 3 & middle & 1{,}024\,$\to$\,256 \\
    TimesFM-2.5 & 231.3M & decoder & 20 & no & last 16{,}384 & 1 & native & 1{,}280\,$\to$\,256 \\
    TimesFM-3 & 330.7M & decoder & 20 & yes & last 15{,}360 & 3 & middle & 1{,}280\,$\to$\,256 \\
    Toto-Open-Base & 151.3M & decoder & 12 & yes & whole & 1 & native & 768\,$\to$\,256 \\
    Timestral-5M & 5.2M & patch & 8 & yes & last 32{,}768 & 3 & quarter & 192 \\
    Timestral-28M & 27.8M & patch & 12 & yes & last 32{,}768 & 3 & quarter & 384\,$\to$\,256 \\
    Timestral-123M & 122.6M & patch & 20 & yes & last 32{,}768 & 3 & quarter & 640\,$\to$\,256 \\
    Timestral-209M & 209.3M & patch & 24 & yes & last 32{,}768 & 3 & quarter & 768\,$\to$\,256 \\
    \textbf{Saturn-1M} & 0.97M & encoder & 8 & yes & whole & 4 & middle & 96 \\
    \textbf{Saturn-10M} & 10.6M & encoder & 8 & yes & whole & 4 & middle & 320\,$\to$\,256 \\
    \textbf{Saturn-20M} & 20.8M & encoder & 8 & yes & whole & 4 & middle & 448\,$\to$\,256 \\
    \bottomrule
  \end{tabular*}
\end{table}

\paragraph{Input.} CAFE passes raw values and leaves any normalisation to the model: Mantis, for example, normalises each input,
TimesFM-2.5, TimesFM-3 and Toto scale with running statistics, and Chronos-2 and Timestral apply an arcsinh scaling. What a model does inside is part of
the model under test. The length of the input is set by the task. On A every model sees windows of 256 samples, and each
window's score goes to its centre step, so the score at a step uses the 128 samples after it; the causal variant, with each
score at the window's end, is reported as a sensitivity check (\autoref{sec:results}). On FE every model sees the last 512 samples before the
forecast time. A longer, variable history was considered and dropped, because the stored length alone predicts the FE labels
slightly. Models with a longer native context, such as Chronos-2, TimesFM-2.5 and Toto, therefore lose context on FE; Saturn was trained on inputs of 512 samples.

On C the input is the whole recording, which can be far longer than 512 samples, and here CAFE gives each model the input its
design accepts. Mantis, NuTime and kumo-forecast take exactly 512 samples, so a longer recording is block-averaged to 512: each output
sample is the mean of an equal share of the recording. Every other model receives the most recent samples of the recording, up to
its documented context (\autoref{tab:cafe-encoders}). A recording shorter than 512 samples is stretched to 512 by linear
interpolation for every model. Shrinking every recording to 512 samples for every model would give all of them the same input,
but it would discard the detail that long-context models are built to read and would test them on an input they were not
designed for; we chose to evaluate each model as its authors intend it to be used.

\paragraph{Channels.} The embedding of a recording has one block per channel. Mantis, NuTime, kumo-forecast and TimesFM-2.5
encode each channel on its own; Chronos-2, TiRex-2, t0, TimesFM-3, Toto, Timestral and Saturn mix information across channels.
Either way the readout is taken per channel, so every model hands the head one block for each channel.

\paragraph{Readout.} A \emph{readout} is the tensor a model hands to the head. The most useful features of a frozen encoder
need not sit in its last block. Linear probes \citep{alain_understanding_2017} find the strongest features in intermediate layers of
image, language and time-series models \citep{chen_generative_2020,skean_layer_2025,wilinski_exploring_2025}. CAFE therefore
offers each model up to four readouts (\autoref{fig:cafe-readouts}) and picks one per model on validation data. Each pairing of
a C validation split with an FE validation fold votes for the readout with the highest validation CAFE score, and the readout
with the most votes is picked. No test value enters the choice, and the same readout serves all three tasks. The rule picks an
inner block for 13 of the 16 ranked models: the middle block for 7 and the quarter block for 6 (\autoref{tab:cafe-encoders}). Four of those models (Timestral, t0, kumo-forecast and TimesFM-3) offer 3 distinct readouts rather than 4 because they have no separate native embedding, making the native and final readouts identical.

\newcommand{\ReadoutTable}{%
    \renewcommand{\arraystretch}{1.1}
    \begin{tabularx}{\linewidth}{@{}>{\bfseries}l >{\raggedright\arraybackslash}X@{}}
      \toprule
      \normalfont readout & taken from \\
      \midrule
      native & the model's own embedding: its final CLS token (Mantis, NuTime), its mean over all output tokens
        (Chronos-2), the embedding its library computes from all its blocks (TiRex-2), the final readout where no embedding is released (TimesFM, Toto,
        Timestral, t0, kumo-forecast), or the mean over patches and channels \\
      final & block $L$, the mean over the patches of the context \\
      middle & block $\lfloor L/2\rfloor$, the mean over the patches \\
      quarter & block $\lceil L/4\rceil$, the mean over the patches \\
      \bottomrule
    \end{tabularx}
}
\begin{figure}[t]
\iflatexml
  \centering
  \includegraphics[width=0.4\linewidth]{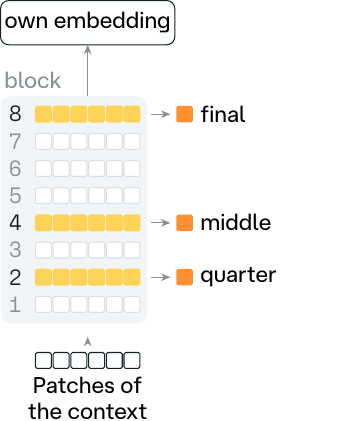}
\else
  \begin{minipage}[c]{0.33\linewidth}
    \centering
    \includegraphics[width=\linewidth]{figures/cafe/readouts.pdf}
  \end{minipage}\hfill
  \begin{minipage}[c]{0.64\linewidth}
\ReadoutTable
  \end{minipage}
\fi
  \caption{Readouts of the frozen encoder. Each model passes the head one of four readouts: its own
    embedding, or the mean over patch tokens at the quarter, middle or final block. The encoder is drawn
    with $L = 8$ blocks, as in Saturn, so the quarter and middle means read blocks~2 and~4 (yellow).
    Blocks count from the input; the final block is read after the model's final normalisation, inner
    blocks before it. Means exclude special tokens (CLS, register) and padding-only patches. Each model
    uses one readout on all three tasks. Readouts are computed per channel and concatenated, except
    Saturn's own embedding, which is a single vector.}
  \label{fig:cafe-readouts}
\end{figure}
\iflatexml
\begin{center}
\ReadoutTable
\end{center}
\fi

\paragraph{Standardisation.} Every embedding is standardised the same way before a head sees it. Each column is clipped at the 0.1st and 99.9th percentiles and z-scored with the mean and standard deviation of the training material. That material is the C training split, the anomaly-free prefix of each A series and the training rows of each FE fold, so no test value enters the scale. A constant column becomes zero. On C and FE, embeddings wider than 256 columns per channel are reduced to 256 columns per channel, at most 8{,}192 in total, by one Gaussian random projection. The projection is drawn once from a fixed seed and shared across models, datasets and folds; it is not fitted to any model or dataset. Narrower embeddings keep their width.

\paragraph{Against pipelines fitted per dataset.} A frozen foundation model with a light head nearly matches pipelines trained for each dataset, and on FE it beats them.
On C, Saturn-20M scores 84.1, within two points of the specialist MultiROCKET-Hydra
\citep{tan_multirocket_2022,dempster_hydra_2023}, which is trained on every dataset and reaches 86.1. On FE, Saturn-20M scores 73.0, above strong classical methods such as LightGBM (71.7). As these references are task- and dataset-specific models, they are not ranked alongside the foundation models.

\subsection{A difference counts only when it beats test noise}
\label{sec:cafe-verdicts}

Every comparison is paired: two models are compared on the same datasets and on the same bootstrap resamples of their test
material, so each difference between two models has its own 95\% interval. One model is better than another when the paired
test, corrected for every comparison in the ranking, says so, and two models are practically equal when the interval of their
difference lies within $\pm1.96$ noise SDs. The noise SD, 0.51, is the standard deviation of the CAFE difference between two
models trained once each, when the pretraining seed, the test material and the heads all change.

\paragraph{Ratings.} The CAFE score compares models on averages and does not show how often one model scores above another
dataset by dataset. CAFE therefore also rates the models from one-on-one matches: every pair of models meets once on every
dataset, the higher score wins the match, and a gap smaller than 1.96 noise SDs is a draw. The ratings are a Bradley--Terry
fit to all matches at once, on the Elo scale (400 points for odds of 10 to 1, with a fixed random projection of the raw input
in place of an encoder at 1000), and each task weighs one third.

\section{Saturn}\label{sec:saturn}
\subsection{An encoder maps every input window to its latent state}
\label{sec:setup}

An input window $X \in \mathbb{R}^{C \times T}$ holds $T$ steps of $C$ channels, and $x_c \in \mathbb{R}^T$
denotes channel $c$. We learn an encoder
\begin{equation}
  f_\theta : \mathbb{R}^{C \times T} \to \mathbb{R}^{C \times N \times d}, \qquad X \mapsto H,
  \label{eq:encoder}
\end{equation}
which gives one $d$-dimensional token per channel per time patch, where $N=T/P$ is the number of patches with patch-width $P$ each, from unlabelled synthetic windows
only (Section~\ref{sec:data}). After pretraining, $f_\theta$ is frozen, and each task of
Section~\ref{sec:cafe} reads a pooled state of $H$ with a light head (Section~\ref{sec:cafe-tasks}).
Three properties of sensor data constrain the design.
\begin{enumerate}[label=(P\arabic*)]
  \item \emph{Channel count and order vary.} Recordings hold anywhere from one signal to several dozen, in no canonical order. The encoder must accept any number of signals and give the same output for any order.
  \item \emph{Units and ranges vary.} Signals differ by orders of magnitude and training can become unstable as a result, yet an absolute value is sometimes essential to answer our 3 questions. Standardising each signal makes shapes comparable but discards that value, so the encoder must keep it.
  \item \emph{Timing defines events.} When an event will happen depends on when its precursor (a strongly correlated indicator of an oncoming event) began, how fast it develops and how far one signal lags another. The representation must encode this timing information.
\end{enumerate}
(P1) and (P2) shape the encoder (Section~\ref{sec:architecture}); (P3) shapes the pretraining
objective (Section~\ref{sec:objective}).

\subsection{One encoder takes any number of channels at any scale}
\label{sec:architecture}

\paragraph{Signature.} An input tokenizer layer turns a window into a token tensor
$H^{(0)} \in \mathbb{R}^{C \times N \times d}$. $L$
Transformer blocks map it through state transformations keeping the same input shape throughout, and attention-pooling reduces the final state representation map to a single vector:
\begin{equation}
  X \xrightarrow{\ \text{input tokenizer}\ } H^{(0)} \xrightarrow{\ \text{block } 1\ } H^{(1)}
    \longrightarrow \cdots \xrightarrow{\ \text{block } L\ } H^{(L)} \xrightarrow{\ \text{pool}\ }
    h \in \mathbb{R}^{d}.
  \label{eq:signature}
\end{equation}
No block merges channels; all mixing across channels happens inside attention.

\paragraph{Input layer.} To address (P2), each channel is standardized over the window,
$\tilde x_c = (x_c - \mu_c)/\sigma_c$~\citep{kim_reversible_2022}, so that its shape is encoded
independently of its scale. Standardizing alone would discard the level, so the input layer
re-injects it: a shared linear map $W_\ell$ embeds $\ell_c = (\mu_c, \log(1 + \sigma_c))$ and adds it
to every token of channel $c$. Each patch becomes one token through the three branches of the Mantis
token generator~\citep{feofanov_mantis_2026},
\begin{equation}
  H^{(0)}_{c,n} = \mathrm{Fuse}\bigl(\mathrm{Conv}_1(\tilde x_c)_n,\ \mathrm{Conv}_2(\nabla \tilde x_c)_n,\
    \mathrm{Stat}(x_{c,n})\bigr) + W_\ell\, \ell_c,
  \label{eq:tokens}
\end{equation}
where the two convolutions read the standardized signal and its first difference with a
non-causal kernel of 41 steps, wider than the patch, and are pooled to the patch grid, and
$\mathrm{Stat}$ embeds the mean and standard deviation of patch $n$. All weights in
\eqref{eq:tokens} are shared across channels (P1), so the same encoder embeds any number of channels.

\paragraph{Blocks.} To address (P1), channels are mixed by self-attention, which handles any number of
tokens and has no built-in order~\citep{vaswani_attention_2017}. Each block is a pre-norm Transformer
block~\citep{xiong_layer_2020} with bidirectional attention over all $C \cdot N$ tokens of the
window, across time and across channels. Rotary position embeddings~\citep{su_roformer_2024} encode
the time-patch index $n$. Each token carries its channel's mean and standard deviation, and its convolutions overlap the neighboring patches of the same channel. Long skip connections, as in
U-Net~\citep{ronneberger_u-net_2015}, feed early states into late blocks: the input of block
$L + 1 - i$ is $H^{(L-i)} + H^{(i)}$ for $i = 1, \dots, L/2 - 1$. The block ends with a final LayerNorm operation.

\paragraph{Sizes.} Saturn comes in three widths that share this layout, with $L = 8$, $P = 16$ and
$T = 512$ (Table~\ref{tab:saturn-sizes}). The head count keeps the head dimension at 48 or 64, and
$d_{\mathrm{ff}} = 4d$.

\begin{table}[t]
  \centering
  \small
  \caption{Saturn sizes. All have $L = 8$ blocks, patch $P = 16$ and context $T = 512$. Parameters
  count the encoder; the predictor and projector used in pretraining are discarded.}
  \label{tab:saturn-sizes}
  \begin{tabular}{@{}lrrrr@{}}
    \toprule
    Model & $d$ & Heads & $d_{\mathrm{ff}}$ & Parameters \\
    \midrule
    Saturn-1M   &  96 & 2 &   384   &    972{,}768 \\
    Saturn-10M  & 320 & 5 & 1{,}280 & 10{,}625{,}600 \\
    Saturn-20M  & 448 & 7 & 1{,}792 & 20{,}782{,}272 \\
    \bottomrule
  \end{tabular}
\end{table}

\subsection{Saturn learns by predicting how a time warp moves the representation}
\label{sec:objective}

\begin{figure*}[t]
  \centering
  \includegraphics[width=\textwidth]{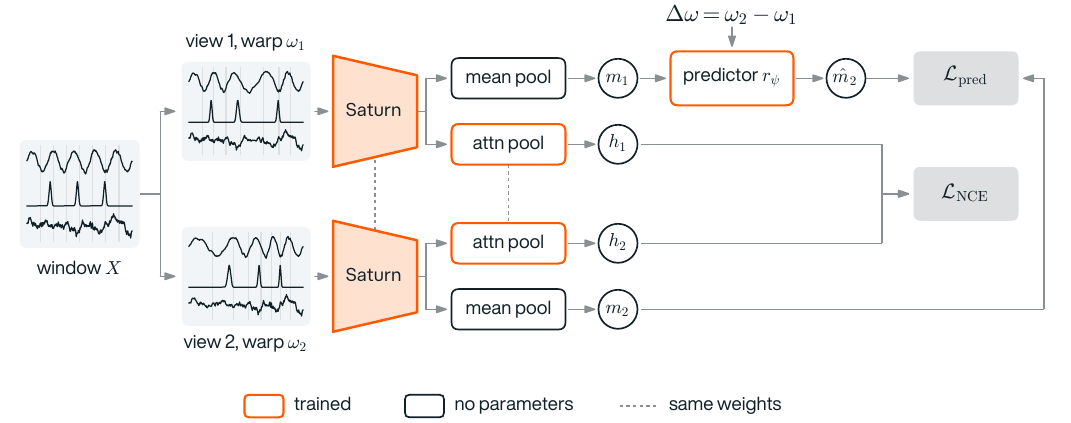}
  \caption{Saturn pretraining: latent warp prediction with a contrastive regulariser. Two smooth monotone time warps $\omega_1, \omega_2$ of the same window give two views; vertical lines mark equal steps of the original clock, and the warp strength is exaggerated for legibility. Both views pass through the same encoder, both with gradient. The predictor $r_\psi$ reads the mean pool $m_1$ and, conditioned on the warp difference $\Delta\omega$, predicts $m_2$; it also predicts $m_1$ from $m_2$ under $-\Delta\omega$ ($\mathcal{L}_{\mathrm{pred}}$). The attention pools $h_1, h_2$ enter the InfoNCE term through a shared projector, not drawn, with the other windows in the batch as negatives. The predictor and the projector are discarded after pretraining.}
  \label{fig:saturn-arch}
\end{figure*}

(P3) rules out invariance learning. Standard view-invariance methods make the representations of two augmented views agree, and so discard what the augmentation changes~\citep{tian_what_2020,
xiao_what_2021}. With time warps as the augmentation, they would discard exactly the timing that (P3)
asks the representation to keep. Saturn keeps the warp and makes it predictable instead. It is a
joint-embedding predictive architecture~\citep{lecun2022path, assran_self-supervised_2023} whose
target is not a masked region of the window but a re-timed copy of it: two views of a window differ
only by a time warp, and a predictor, told the parameters of both warps, maps the representation of
one view to that of the other. Predicting a representation, rather than an image, under a known
transformation follows conditioned predictors in vision~\citep{garrido_self-supervised_2023,
assran_v-jepa_2025}. A contrastive term between the same two views prevents collapse
(Figure~\ref{fig:saturn-arch}). The objective has exactly these two terms. After pretraining, the
predictor and the projector are discarded.

\paragraph{Warped views.} A warp resamples a window along a smooth monotone map of its time
axis~\citep{le_guennec_data_2016, um_data_2017}. Let $u \in [0, 1]$ be normalised time. For each view we draw a
strength $s \sim \mathcal{U}(0, 0.3)$ and six evenly spaced values $g_1, \dots, g_6 \sim \mathcal{N}(0, s^2)$, and
let the log-speed $g(u)$ interpolate them linearly. Integrating the speed $e^{g}$ gives the map
\begin{equation}
  \tau(u) = \frac{\int_0^u e^{g(v)}\,dv}{\int_0^1 e^{g(v)}\,dv},
  \label{eq:warp}
\end{equation}
and the view is $X^{\omega}_c(u) = X_c(\tau(u))$. The larger $s$, the more the speed varies along the window, and
$s = 0$ gives $\tau(u) = u$, the original window. Where the warp
speeds the window up, the stretch spans several time steps and the view takes their average; where it slows down,
the view interpolates between two. All
channels share one warp, so they stay aligned with each other and only the general tempo changes. A view is summarized by
$\omega = (s, \kappa)$, where the skew $\kappa = g_6 - g_1$ is the net change of log-speed across the window; for
$\kappa > 0$ the view plays faster at its end than at its start. The two views $X^{\omega_1}, X^{\omega_2}$ of a
window are drawn independently, and $\Delta\omega = \omega_2 - \omega_1$.

\paragraph{Latent warp prediction.} Let $m_k$ be the mean of the final state $f_\theta(X^{\omega_k})$.
The predictor is a residual MLP, $r_\psi(m, \Delta\omega) = m + \mathrm{MLP}_\psi\bigl([m;\,
\gamma(\Delta\omega)]\bigr)$, where $\gamma$ is a Fourier feature map~\citep{tancik_fourier_2020}. It
predicts in both directions, and the condition changes sign with the direction:
\begin{equation}
  \mathcal{L}_{\mathrm{pred}} = \tfrac{1}{2}\Bigl(
    \bigl\| r_\psi(m_1, \Delta\omega) - m_2 \bigr\|_2^2 +
    \bigl\| r_\psi(m_2, -\Delta\omega) - m_1 \bigr\|_2^2 \Bigr).
  \label{eq:lpred}
\end{equation}
The prediction stays in representation space: the encoder is never asked to reproduce the resampled
values, only to make one view's representation predictable from the other's and the warps between
them. Both views receive gradient; there is no stop-gradient and no moving-average target that is typical in other JEPA-based approaches.

\paragraph{Contrastive regularizer.} $\mathcal{L}_{\mathrm{pred}}$ is minimized by an encoder that
maps every window to the same vector. The attention pool reduces each view's final state to $h_k$, a
two-layer MLP projector $g_\phi$ maps it to $z_k = g_\phi(h_k)$, and an InfoNCE
term~\citep{oord_representation_2019, chen_simple_2020} makes the two views of a window the positive
pair and the other windows of the batch the negatives. With $s_{ij} = \cos(z_{1,i}, z_{2,j}) / \tau$ and $s_{ji} = \cos(z_{1,j}, z_{2,i}) / \tau$
over a batch of $B$ windows,
\begin{equation}
  \mathcal{L}_{\mathrm{NCE}} = -\frac{1}{2B} \sum_{i=1}^{B} \Bigl(
    \log \frac{e^{s_{ii}}}{\sum_{j} e^{s_{ij}}} +
    \log \frac{e^{s_{ii}}}{\sum_{j} e^{s_{ji}}} \Bigr).
  \label{eq:lnce}
\end{equation}
The term asks only that two views of a window be closer to each other than to other windows. It acts
on a projection of the attention pool, while the predictor reads the mean of the token grid, so the
two terms constrain different readouts of the same state. The objective is
\begin{equation}
  \mathcal{L} = \mathcal{L}_{\mathrm{pred}} + \lambda\, \mathcal{L}_{\mathrm{NCE}},
  \qquad \lambda = 1.6,\ \tau = 0.2.
  \label{eq:lsaturn}
\end{equation}

\subsection{All sizes share one training recipe}
\label{sec:training}

All sizes use one recipe: AdamW~\citep{loshchilov_decoupled_2019} with learning rate
$3 \times 10^{-4}$, weight decay 0.01 and gradient clipping at 1.0, a cosine schedule with 2\% linear
warm-up, bf16 precision and a global batch of 512 windows. Each model sees every window of its corpus
once. Saturn-20M is trained on the synthetic corpus of Section~\ref{sec:data}, about 11 hours on four GH200 GPUs.

\section{Pretraining data}\label{sec:data}
\subsection{The generator replaces stateless signal priors with stateful physical systems}
\label{sec:synthetic}

Synthetic pretraining corpora for time-series models inherit two simplifications from their
generators. First, their signals come from generic function priors: Gaussian-process (GP) kernels
and their compositions, or linear, exponential and level-shift means with GP texture \citep{xie_cauker_2026}.
These are not the processes that sensors on physical systems record. Second, their channels are
coupled by fixed functions of current or lagged parent values on an acyclic graph: instantaneous
nonlinear activations \citep{xie_cauker_2026}, or lagged linear and gated nonlinear structural models, mixing and
cointegration \citep{podest_tirex-2_2026}. However rich these are, a child's value at time $t$ is a function of a few
parent samples; the coupling has no state and no feedback.

The second simplification rests on a mistaken picture of what a multichannel recording is. A
generator that computes each channel from its parents treats the recording as a network of
signals, in which the present of every channel is fixed by the recent values of the others. The
world is not such a network. The sensors on a machine read out a state (the heat stored in a
component, the charge in a battery, the energy in a vibrating structure, the position of a
switch), and its inputs only move that state. What a sensor shows depends on the inputs and on everything that
came before them.

\begin{figure*}[t]
  \centering
  \includegraphics[width=\textwidth]{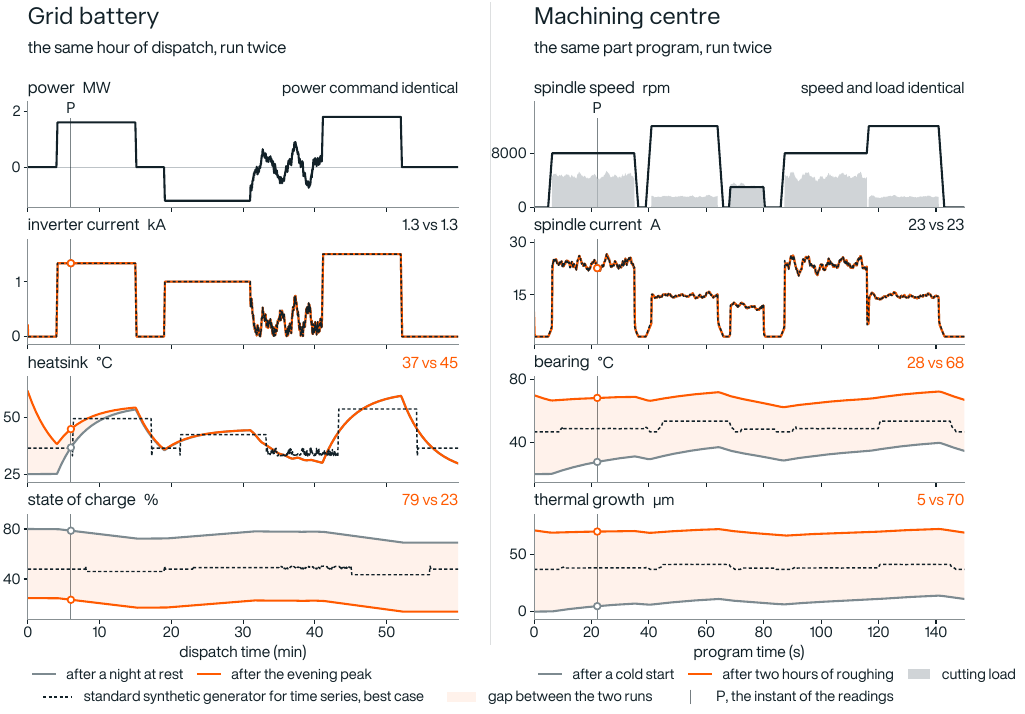}
  \caption{Same inputs, different state, in a grid battery (left) and a machining centre (right). Simulated.}
  \label{fig:coupling}
\end{figure*}

Figure~\ref{fig:coupling} makes the difference concrete. A grid battery runs the same hour of dispatch twice, once after a night at rest and once after the evening peak. Six minutes in, both runs discharge 1.6 MW through the same inverter current, yet one inverter heatsink is at 37 °C and the other at 45 °C, and one battery holds 79\% of its charge and the other 23\%. The difference is the state of the battery, set by hours that no window of the current inputs contains. A standard synthetic generator computes each channel as a fixed function of its parents, so it maps identical inputs to identical outputs. Even the function that fits both runs best returns one trace, wrong for each. The gap grows with memory. The inverter current forgets within a second and is identical in both runs; the heatsink forgets within minutes and differs early in the hour; the state of charge integrates the day and differs throughout. A machining centre behaves the same way. When it runs the same part program after a cold start and after two hours of roughing, the spindle current is identical, but the bearings run 40 °C hotter and the spindle has grown by \SI{70}{micrometer} instead of 5, an order of magnitude beyond the tolerance of a precision part

This is the information a monitoring model needs. The regime of a machine, whether it operates
normally and whether an event is coming are properties of its state, not of its latest inputs.
An encoder pretrained on stateless couplings learns the shapes of signals and the lags between them, but it never meets a system with a hidden internal state, so the same inputs always produce the same output, and it has no reason to represent one. We keep the principle of sampling the structure rather than designing it, but
replace both simplifications: signals come from physically typed processes, and channels are
coupled by dynamical systems with memory, saturation, hysteresis and feedback.

\begin{figure*}[t]
  \centering
  \IfFileExists{figures/Saturn/method_overview.pdf}{%
    \includegraphics[width=\textwidth]{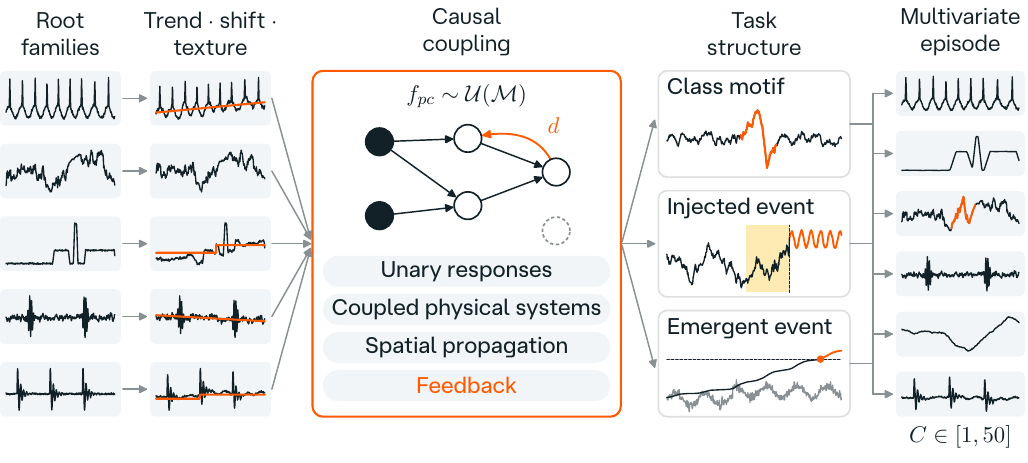}}{%
    \fbox{\parbox[c][5cm][c]{0.95\textwidth}{\centering method\_overview.pdf (in Overleaf)}}}
  \caption{Generator overview. Root signals are drawn from five physically typed families and
  composed with optional trends, level shifts and Gaussian-process texture. They are coupled
  through a randomly sampled causal graph whose edges are dynamical mechanisms with sampled
  parameters; cycles close only through delayed edges ($d$). Local class motifs
  (classification, anomaly identification), injected events with precursors and emergent events
  (event forecasting) are then added, giving episodes of $C\in[1,50]$ channels. All traces are generator draws; columns are
  independent examples and the graph is schematic.}
  \label{fig:method}
\end{figure*}

\paragraph{Root signals.} Every signal that enters a panel from outside the graph is drawn as
\begin{equation}
  x_v(t) = (1 - w_v)\,\bigl[F_v(t) + \tau_v(t) + s_v(t)\bigr] + w_v\, g_v(t),
  \qquad w_v \sim \mathcal{U}(0.15,\, 0.6),
  \label{eq:root}
\end{equation}
where $F_v$ comes from one of five families, typed by the physical process that produces the
signal rather than by the statistics of a reference archive:
\begin{itemize}
  \item \textbf{Quasi-periodic cycles} (reciprocating compressors, pumps, presses, robot cycles): a
        cycle template whose every repetition is stretched by a random jitter, with a sharp
        transient at a fixed phase, as a valve closing once per stroke.
  \item \textbf{Correlated noise} (temperature, pressure, concentration): $1/f$-like noise,
        optionally bounded by a soft limit, under a slow periodic contour.
  \item \textbf{Regime switching} (relays, state machines, valve positions): piecewise-constant
        levels with smoothed transitions, occasionally jumping far beyond the typical range.
  \item \textbf{Broadband noise with bursts} (vibro-acoustics, turbulence with gusts): fast noise
        under a sparse train of high-amplitude bursts.
  \item \textbf{Ringing impulses} (bearing and gear faults, relay chatter): a sparse train of
        impulses, random or periodic, each exciting a resonator that rings and decays.
\end{itemize}
A domain draws the knobs of its family once, uniformly over each knob's full range. The families
are stationary, so non-stationarity is added explicitly. In 35\% of episodes the signals carry a
trend $\tau_v$, either slow and spanning the episode (linear, first-order approach, logistic
transition, a single change of slope) or on a timescale of its own (drift whose slope is redrawn
every 64--512 steps, set-point ramps). With probability 0.3 a level shift $s_v$ moves the signal
once. Finally $g_v$, a GP draw from a bank of 20 kernels, adds texture the families do not cover.

\paragraph{Coupling.} For a panel of $C > 1$ channels, half are \emph{free}: independent draws of Equation \eqref{eq:root} with no connection to anything. Real sensor panels are sparse, and without
unconnected channels a model would learn that every pair of channels is related. The other half
read the nodes of a random causal graph on up to ten nodes, in which every non-root node has one or
two parents. An edge is instantaneous with probability 0.35 and otherwise delayed by up to 96
steps. Each non-root node $c$ is the gain-weighted average of its incoming edges,
\begin{equation}
  x_c(t) \;\propto\; \sum_{p \in \mathrm{pa}(c)} \gamma_{pc}\; f_{pc}[x_p]\,(t - d_{pc}), \qquad d_{pc} \in \{0, \dots, 96\},
  \label{eq:child}
\end{equation}
where each $f_{pc}$ is a causal operator on the parent's history, drawn uniformly from a bank
of 26 mechanisms, with its parameters $\theta$ resampled per edge, so no timescale or threshold
identifies a mechanism. Four mechanisms have no memory: a pure delay, hard and smooth saturation,
and a dead zone. With the weighted sum of \eqref{eq:child}, they cover the static couplings of
earlier generators. The other 22 carry state. Together with feedback, the bank falls into four
classes.
\begin{enumerate}
  \item \textbf{Unary responses.} The edge is a temporal response or a limit: transport and
        distributed delay, first-order relaxation $\tau \dot y + y = x$ at one or two timescales,
        leaky accumulation, second-order resonance
        $\ddot y + 2\zeta \omega_0 \dot y + \omega_0^2 y = x$, saturation and dead zone (both
        memoryless), slew limit, hysteretic switching, backlash and stick-slip. These are the elementary responses of
        sensors and actuators: a temperature lags the power that heats it, a mount rings at its
        natural frequency, a valve opens only past its dead band, a gearbox with play ignores
        small reversals. Under hysteresis and backlash the child depends on the direction from
        which the parent arrived, not only on where the parent is.
  \item \textbf{Coupled physical systems.} The edge drives a multi-state system
        $\dot{\mathbf{s}} = \boldsymbol{\phi}_\theta(\mathbf{s}, x)$ whose states feed back on one
        another, and transmits one of them, $y = s_k$: a DC motor whose back-EMF opposes its
        current, Joule heating with a resistance that rises with temperature, an exothermic reactor
        that can run away, a bilinear power exchange, a Duffing oscillator and a two-link arm. The
        transmitted channel is shaped by states that are never observed, as a motor current
        carries the speed and load that no sensor records. Inferring such hidden states from the
        observed channels is the problem a representation of state has to solve.
  \item \textbf{Spatial propagation.} The parent drives a field
        $\partial_t u = \mathcal{D}_\theta u + b\,x$ at one end, and the field is read at up to
        eight positions: a diffusive network, advection--diffusion, a damped wave, Burgers and
        reaction--diffusion, plus an array of Kuramoto oscillators whose coupling the parent
        modulates. The geometry sets the lag and the attenuation between channels, so the coupling
        is spread over time rather than concentrated at one delay, as heat crossing a battery pack
        or a plume arriving downstream.
  \item \textbf{Feedback.} In 45\% of multichannel episodes, one or two delayed edges
        ($d \in \{8, \dots, 128\}$) point back to an earlier node and close a cycle; the panel is
        then solved by repeated sweeps, each a contraction, until it settles. A single channel
        closes a delayed self-loop $x(t) = (1-\lambda)\,x_0(t) + \lambda\, f[x](t-d)$ with the
        same probability, solved exactly one block of $d$ steps at a time. Feedback is how
        controlled equipment behaves: a thermostat or a recirculating flow returns its output to
        its input, so a signal reflects the loop as much as the drive, and a disturbance echoes at
        the loop delay.
\end{enumerate}
Univariate episodes have no graph but still receive dynamics: their signal passes through a chain
of one to three unary mechanisms before the optional self-loop.

\paragraph{Domains and scale.} Episodes are drawn from a pool of \emph{domains}. A domain fixes
everything shared by recordings of one system: the family and its knobs, the number of channels
$C \in [1, 50]$ and a set of classes. The
graph, mechanisms, delays and noise are resampled for every episode, so a domain is a system, not a
recording. Channel order is permuted. Each channel is then standardised and stored at amplitude
$10^{\,a + b_c}$, with one episode factor $a$ and one channel factor $b_c$, both
$\mathcal{U}(-1, 1)$. A panel spans up to two decades across its channels, as a current, a
temperature and a pressure on one machine do. The rescaling changes the units of each channel but
none of its timing, shape or dependence, so amplitude carries no information about content.

\begin{figure*}[t]
  \centering
  \includegraphics[width=\textwidth]{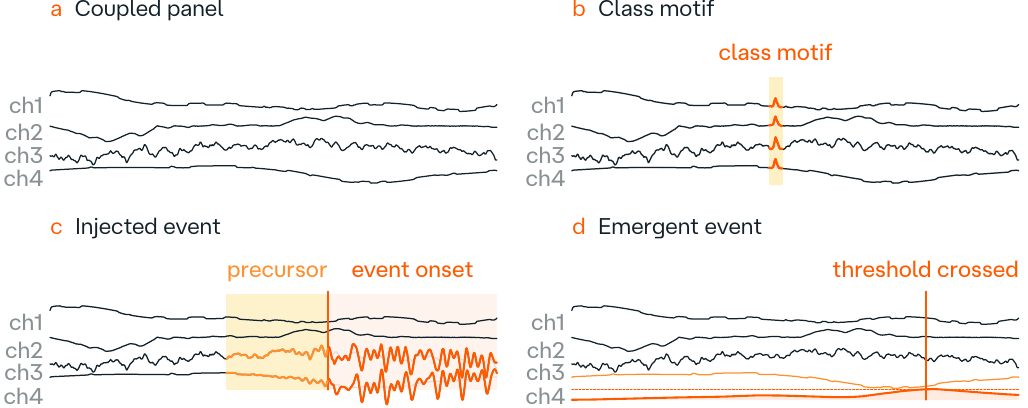}
  \caption{One generated panel and the structure written into it. (a) Four channels as the
  generator couples them. (b) The same panel with a class motif, placed in every channel at the
  class's position. (c) The same panel with an injected event: a precursor on two channels,
  then a change in their spectrum from the onset onward. (d) The same panel, unchanged, with an
  emergent event: a hidden accumulator of one channel's power crosses its own threshold. All
  traces are drawn by the generator.}
  \label{fig:labelled}
\end{figure*}

\paragraph{Labelled structure.} What an operator needs from a recording are the three quantities of Definition~\ref{def:state}: the regime the system is in, whether it operates normally, and whether an event is coming. They decide what is done with a machine: which limits and maintenance rules apply, whether it keeps running, and whether a failure is prevented or only contained. Real corpora rarely contain them: regimes go unrecorded, faults are rare, and the recordings that precede failures are seldom kept. The generator writes all three into the signal and stores their labels with every episode.(Figure~\ref{fig:labelled}).

\begin{itemize}
  \item \textbf{Class motifs} (classification and anomaly identification). Knowing the regime tells an
        operator which limits and schedules apply, and detecting a departure from normal operation
        is the first task of condition monitoring. Each domain owns between 2 and 40 classes. A
        class is a motif composed from two or three primitive shapes (ramps, plateaus, bumps,
        exponential rises and decays, spikes, arcs), so the vocabulary of shapes is unbounded.
        An episode of class $j$ carries motif $m_j$ in every
        channel at the class's position, scaled to each channel's own variability. A class is
        therefore a short departure from dynamics shared by every class of the domain, the same
        kind of difference that separates regimes and marks a local anomaly.
  \item \textbf{Injected events} (event forecasting). Forecasting is what turns monitoring into
        prevention: an event seen coming can be planned for, while an event seen at onset can only
        be contained. It is also the hardest of the three tasks, because the evidence comes before
        the event and is often faint. An event changes the dynamics from its onset onward, a few to
        256 steps after a 512-step context window. It applies one or two of ten operators: a change
        of level, gain, variance, autocorrelation (the critical slowing down before a regime shift),
        spectral lines with sidebands, cross-channel coupling, clipping, intermittency, noise or
        inter-channel lag. Its amplitude ranges from barely visible to obvious, and it touches at
        most 60\% of the channels. In 80\% of events a precursor starts up to 480 steps before
        onset. It is the event's natural early warning, such as rising variance before a change of
        gain, in 65\% of cases and arbitrary otherwise, and it may sit on other channels than the
        event. The corpus thus contains the dynamics that precede events, from clear warnings to
        faint and misleading ones, and how long a precursor lasts and how fast it grows are timings
        the warp objective must keep.
  \item \textbf{Counterfactuals.} Every injected event also enters the corpus without it: a
        \emph{twin}, the same panel with nothing injected, and a \emph{precursor-only} episode, in
        which the warning appears and the event does not. All three share the motif, the
        normalisation and the channel gains. The same background therefore occurs with the event,
        with only its warning, and with neither, so neither an event nor a warning is tied to the
        appearance of a panel. The pairs also give the labels exact counterfactuals, which no
        real system can provide.
  \item \textbf{Emergent events.} Many real failures are not imposed from outside: they build up
        inside the system until a limit is crossed, as a winding overheats. Half of the event
        episodes are built this way. One channel drives an accumulator, the heat
        a component stores from the power it dissipates, and the event is the first time the
        accumulator crosses its own threshold. The precursor is the rise of the accumulator,
        visible first in the channels that drive it. An emergent event cannot be removed without
        changing the dynamics that produce it, so it has no twin.
\end{itemize}

\section{Results}\label{sec:results}
\providecommand{\oursbf}[1]{\leavevmode\rlap{#1}\kern0.25pt\rlap{#1}\kern0.25pt#1}

\begin{figure}[t]
\centering
\includegraphics[width=\linewidth]{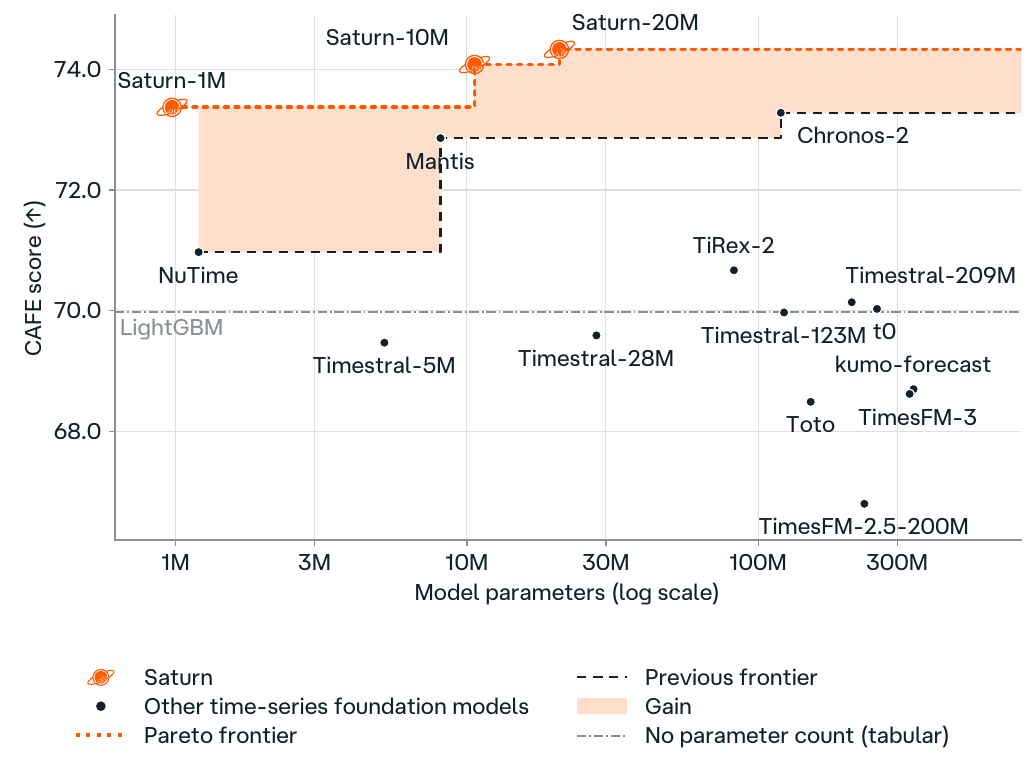}
\caption{CAFE score against parameter count (logarithmic axis). Saturn-1M, Saturn-10M and Saturn-20M (orange) form the
frontier (dotted); the baseline foundation models (dark) form the previous frontier (dashed), and the shaded
area is the gain between the two. LightGBM, a tabular model with no parameter count, is drawn as a grey horizontal line.
Parameter counts as in \autoref{tab:cafe-headline}; Toto-Open-Base-1.0 is shown as Toto in the table.}
\label{fig:results-pareto}
\end{figure}

Sec.\ref{sec:cafe} defines CAFE and the rule by which it judges the difference between two models. In this section, we present the three Saturn models, Saturn-1M, Saturn-10M and Saturn-20M on CAFE against public TSFMs. Saturn-10M and Saturn-20M score above every competing foundation model on the CAFE score, and the three Saturn models improve the pareto-frontier of score against parameter count
(\autoref{tab:cafe-headline}). We also show the per-dataset paired comparisons, reported as Elo ratings, and how the scores change with Saturn's model size.

\subsection{Saturn leads on the CAFE benchmark with fewer parameters than its competitors}
\label{sec:results-released}

We compare Saturn with competing foundation models, among them Mantis, pretrained for
classification~\citep{feofanov_mantis_2026}, and Chronos-2 and Toto, pretrained for
forecasting~\citep{ansari_chronos-2_2025,cohen_toto_2025}, and with LightGBM, a tabular reference model.
\autoref{tab:cafe-headline} gives the scores and parameter counts of every model.

All scores and score differences are reported such that chance is 50 and a perfect score is 100.

The competing foundation models span two orders of magnitude in parameter count, yet their CAFE scores barely grow with size: a forecaster forty times larger scores only marginally higher (Section~\ref{sec:results-released}). We release Saturn at three sizes, 1M, 10M and 20M parameters.
\autoref{fig:results-pareto} shows that Saturn sets the new frontier with its 3 model sizes beating every competing foundation model against its parameter count. Saturn also beats existing foundation models like Mantis, Chronos-2, Timestral e.t.c., despite Saturn 1M having $\sim100\times$ fewer parameters than most of them.
Without Saturn, the best CAFE-score at or below a given size is held by NuTime, Mantis and Chronos-2. Saturn-1M,
Saturn-10M and Saturn-20M lie above this line at every size and form the new frontier. Saturn-20M scores above Chronos-2 with 5.7 times fewer parameters and is the best performing model on all CAFE tasks as seen in \autoref{tab:cafe-headline}.

The CAFE score and the frontier compare models on aggregates, and they do not show how often one model scores above
another on a per-dataset basis. The Elo ratings of CAFE are introduced to fill this gap (\autoref{sec:cafe-verdicts}). The pool holds the baseline foundation
models of \autoref{tab:cafe-headline} and the three Saturn models.

\begin{figure}[t]
\centering
\includegraphics[width=0.9\linewidth]{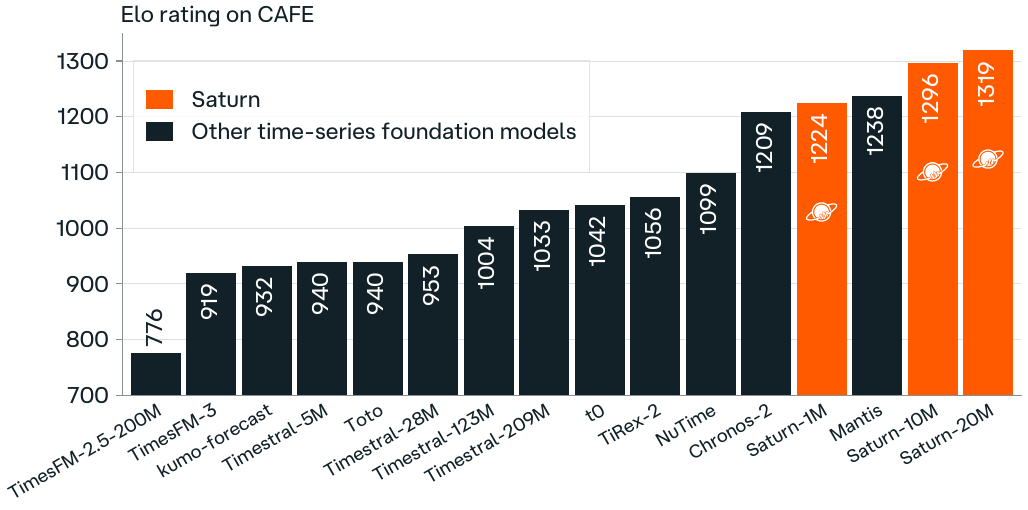}
\caption{Saturn-20M and Saturn-10M hold the two highest Elo ratings on CAFE among all rated foundation models. Elo rating
of Saturn (orange) and the baseline foundation models (dark), from one-on-one comparisons on every dataset; the opening page
shows a subset. Toto-Open-Base-1.0 is Toto.}
\label{fig:results-elo}
\end{figure}

\begin{table}[t]
\centering\small
\caption{Saturn, the baseline foundation models and LightGBM on CAFE: parameter count, the CAFE score and
the task scores, ordered by the CAFE score; the Saturn models are in bold. The other rows are scored with the same protocol. Counts are those of the saved encoder for Saturn and of the whole public
weight files for the other models. NuTime's count ($^{\dagger}$) is an estimate from its
architecture. LightGBM is a tabular model fitted per dataset and has no single parameter count. Toto is labelled
Toto-Open-Base-1.0 in the figures.}
\label{tab:cafe-headline}
\begin{tabular}{@{}lrcccc@{}}
\toprule
Model & Parameters & CAFE & C & A & FE \\
\midrule
\oursbf{Saturn-20M} & \oursbf{20.8M} & \oursbf{74.33} & \oursbf{84.08} & \oursbf{65.92} & \oursbf{72.99} \\
\oursbf{Saturn-10M} & \oursbf{10.6M} & \oursbf{74.08} & \oursbf{83.81} & \oursbf{65.93} & \oursbf{72.49} \\
\oursbf{Saturn-1M} & \oursbf{0.97M} & \oursbf{73.37} & \oursbf{82.44} & \oursbf{65.49} & \oursbf{72.19} \\
Chronos-2 & 119.5M & 73.28 & 83.49 & 64.28 & 72.08 \\
Mantis & 8.1M & 72.86 & 83.76 & 65.45 & 69.36 \\
NuTime & 2.4M$^{\dagger}$ & 70.97 & 82.37 & 65.01 & 65.53 \\
TiRex-2 & 82.5M & 70.67 & 83.51 & 63.27 & 65.24 \\
Timestral-209M & 209.3M & 70.14 & 83.43 & 63.04 & 63.96 \\
t0 & 255.6M & 70.03 & 81.85 & 62.71 & 65.54 \\
LightGBM (tabular) & --- & 69.98 & 77.42 & 60.80 & 71.73 \\
Timestral-123M & 122.6M & 69.97 & 83.28 & 62.79 & 63.84 \\
Timestral-28M & 27.8M & 69.59 & 82.31 & 61.49 & 64.98 \\
Timestral-5M & 5.2M & 69.47 & 82.00 & 61.14 & 65.28 \\
kumo-forecast & 341.2M & 68.70 & 79.84 & 63.56 & 62.69 \\
TimesFM-3 & 330.7M & 68.62 & 81.45 & 62.26 & 62.14 \\
Toto & 151.3M & 68.49 & 79.61 & 63.11 & 62.76 \\
TimesFM-2.5-200M & 231.3M & 66.80 & 79.29 & 60.32 & 60.81 \\
\bottomrule
\end{tabular}
\end{table}
As \autoref{fig:results-elo}
shows, Saturn-20M and Saturn-10M hold the two highest ratings,
ahead of Mantis, and Saturn-1M lies between Mantis and Chronos-2.

As described in \autoref{fig:cafe-readouts}, each model picks its own readout and Saturn-1M, Saturn-10M and Saturn-20M choose the middle block on the leakage-free validation set,
the hidden state after block 4 of 8 before the final normalization, averaged over the time patches of each channel.

On the CAFE
score, Saturn-20M and Saturn-10M are better than every baseline foundation model, among them Chronos-2, the highest-scoring
competitor, and Mantis is the second best competing model. Saturn-1M is practically equal to Chronos-2 and Mantis and better than the remaining baseline foundation models.

\subsection{Every score rises with Saturn's size}
\label{sec:results-scaling}

\begin{figure}[!htb]
\centering
\includegraphics[width=0.8\linewidth]{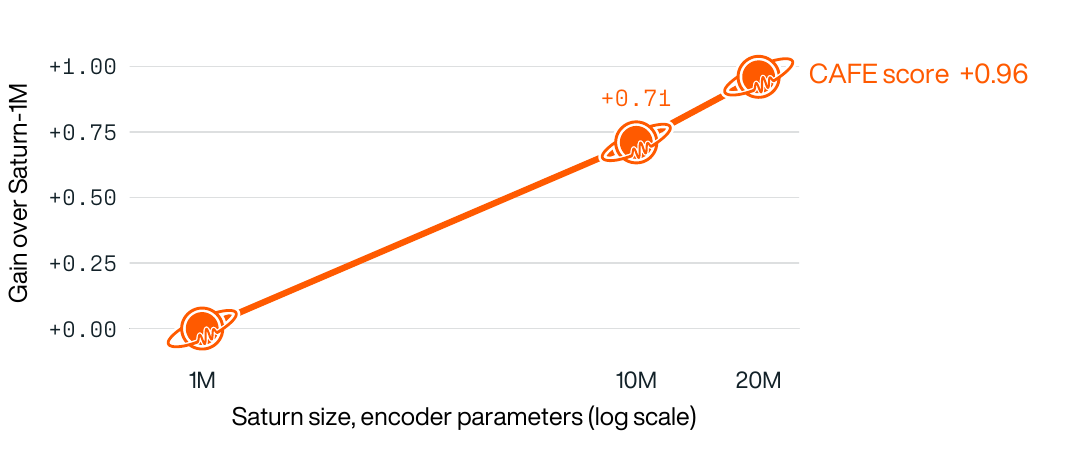}
\caption{Every score rises from Saturn-1M to Saturn-20M, Gain of the main score over Saturn-1M, in points, against the number of encoder parameters on a logarithmic axis; the CAFE score in
orange. \autoref{tab:cafe-headline} gives the scores themselves and those of the other models.}
\label{fig:results-size}
\end{figure}

As \autoref{tab:cafe-headline} and \autoref{fig:results-size} show, every score rises from Saturn-1M to Saturn-20M. The
step from Saturn-1M to Saturn-10M is larger than the step from Saturn-10M to Saturn-20M, and the score improvement with model and data-scaling is consistent. This justifies efforts on further model and synthetic data scaling, which is an active part of our future work.

\clearpage
{\renewcommand{\FloatBarrier}{}\section{Conclusion}\label{sec:conclusion}}
We introduced CAFE, an open benchmark evaluating one frozen representation across state classification, anomaly
identification, and event forecasting on 46 real physical-system datasets, and Saturn, a family of time-series
foundation models pretrained solely on synthetic physical dynamics and trained explicitly to recover the underlying
state. Without seeing a single real recording, Saturn-20M ranks first across 16 foundation models on CAFE in both
aggregate score and Elo rating with 5.7 to 16 times fewer parameters than leading forecasters. Beyond CAFE, the same frozen
representation transfers directly to real industrial problems: it ranks first on TSB-AD-M multivariate anomaly
identification (\autoref{app:tsbad}), leads zero-shot sensor-type identification on real industrial plants
(\autoref{app:sensor}), and supports competitive zero-shot forecasting on IND-Eval when paired with a
synthetic-trained forecasting head (\autoref{app:indeval}).

Focusing on representation learning is the right direction for time-series foundation models in physical AI.
Industrial and physical assets are heavily sensorized, making multivariate time series one of the primary
modalities through which the physical world is observed. Yet raw sensor streams are noisy, high-dimensional, and
heterogeneous across machines, which makes operating directly on raw waveforms brittle and expensive to scale. A
strong encoder acts as a clean lens onto that reality, filtering measurement noise and compressing raw recordings
into a compact latent state $s_t$ that captures the underlying dynamics and characteristics. Once that state is reliably extracted,
new capabilities can follow directly. True
in-context learning becomes practical across both new assets and new tasks: because the encoder already strips out
sensor noise and organizes scale differences into a structured latent space, a frozen model can solve classification, anomaly
identification, and event forecasting on unseen machines from a handful of labelled examples in a single forward
pass, without further training or fine-tuning any task head. In addition a compact latent state provides the substrate for
physical world models: paired with an action-conditioned predictor, $(s_t, a_t) \to s_{t+1}$, it enables
counterfactual simulation of control interventions thereby allowing closed-loop planning in latent space before acting on real
hardware.

Saturn is one of the core components we have built for the Forgis Industrial World Model. Truly understanding,
optimizing, and controlling real factories requires a strong time-series encoder at its foundation, working
alongside action-conditioned dynamics. This is a first step toward self-optimizing factories, industrial systems
that continuously infer their own state, anticipate failures before they occur, and adapt their operations in real
time. CAFE and Saturn are open-access, and we invite researchers and industrial teams to benchmark their encoders on CAFE
as the field moves from forecasting curves to world models for complex physical environments.

\section*{Acknowledgements}
This work was supported as part of the Swiss AI initiative by a grant from the Swiss National Supercomputing Centre (CSCS) under project ID a0290 on Alps.

\clearpage
\bibliographystyle{plainnat}
\bibliography{refs_gem,references}

\clearpage
\appendix
\let\AppendixSection\section
\renewcommand{\section}{\clearpage\suppressfloats[t]\AppendixSection}
\section{Beyond CAFE: frozen Saturn leads TSB-AD multivariate anomaly identification}
\label{app:tsbad}

\begin{figure}[!ht]
  \centering
  \includegraphics[width=\linewidth]{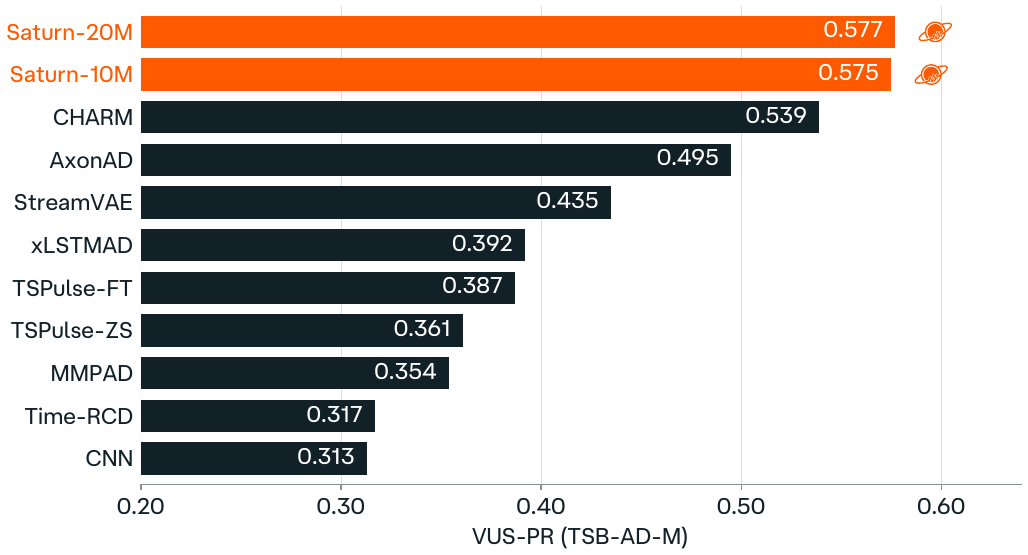}
  \caption{TSB-AD-M leaderboard (VUS-PR) with frozen Saturn inserted into CHARM's own pipeline. Both Saturn sizes rank
  first. CNN is the best of the 23 baselines in the TSB-AD paper.}
  \label{fig:tsbad-leaderboard}
\end{figure}

To demonstrate the strength of Saturn beyond CAFE, we entered TSB-AD \citep{liu_elephant_2024}, the reference benchmark for
time-series anomaly identification. We used its multivariate track, TSB-AD-M, because real physical systems are
multivariate. We took the pipeline of the current leader, swapped their foundation model for Saturn, and changed nothing
else. With that one swap, Saturn ranks first (\autoref{fig:tsbad-leaderboard}). Saturn was pretrained only on synthetic
data and TSB-AD played no part in building or selecting it. The leaderboard is the one at
the repository's latest commit (20 October 2026).

\paragraph{Setup.}
The leader, CHARM, scores each point by how far its window is from the known-normal start of the series. It combines
two signals: the distance between foundation-model embeddings, and the distance between simple window statistics
(mean, standard deviation, minimum, maximum and range). We kept this pipeline exactly and replaced CHARM's embeddings
with frozen Saturn embeddings. The one adaptation is that Saturn keeps one embedding per channel instead of averaging
the channels, because it encodes channels jointly. Results are on the official 180 evaluation series, with the
leaderboard's metric (VUS-PR).

\begin{table}[!ht]
\centering
\small
\caption{TSB-AD-M, 180 evaluation series, VUS-PR (higher is better). The statistics-only row is the pipeline with no
foundation model at all.}
\label{tab:tsbad}
\begin{tabular}{lcc}
\toprule
Method & VUS-PR & vs CHARM \\
\midrule
\textbf{Saturn-20M} & \textbf{0.577} & $+0.038$ \\
\textbf{Saturn-10M} & \textbf{0.575} & $+0.035$ \\
CHARM (previous leader) & 0.539 & -- \\
Statistics only, no foundation model & 0.504 & $-0.035$ \\
AxonAD (next entry) & 0.495 & $-0.044$ \\
CNN (best of 23 TSB-AD baselines) & 0.313 & $-0.226$ \\
\bottomrule
\end{tabular}
\end{table}

\paragraph{Results.}
Saturn-10M scores 0.575 against CHARM's 0.539: $+3.5$ points over the leader and $+8.0$ over the next entry. It wins on
102 of the 180 series and on 11 of the 17 source datasets. Saturn-20M confirms the result (0.577).

The gain comes from the representation. The statistics part of the pipeline is the same for both, and on its own it
scores 0.504. CHARM's foundation model adds $+3.5$ points on top of it, while Saturn adds $+7.0$, twice as much
(\autoref{tab:tsbad}).

The biggest gains are on many-channel industrial and space telemetry: MSL ($+0.20$), GHL ($+0.15$), SWaT ($+0.06$) and
Exathlon ($+0.05$). CHARM stays ahead on physiological recordings.

\section{Beyond CAFE: frozen Saturn tags industrial sensors}
\label{app:sensor}

\begin{figure}[!ht]
  \centering
  \includegraphics[width=\linewidth]{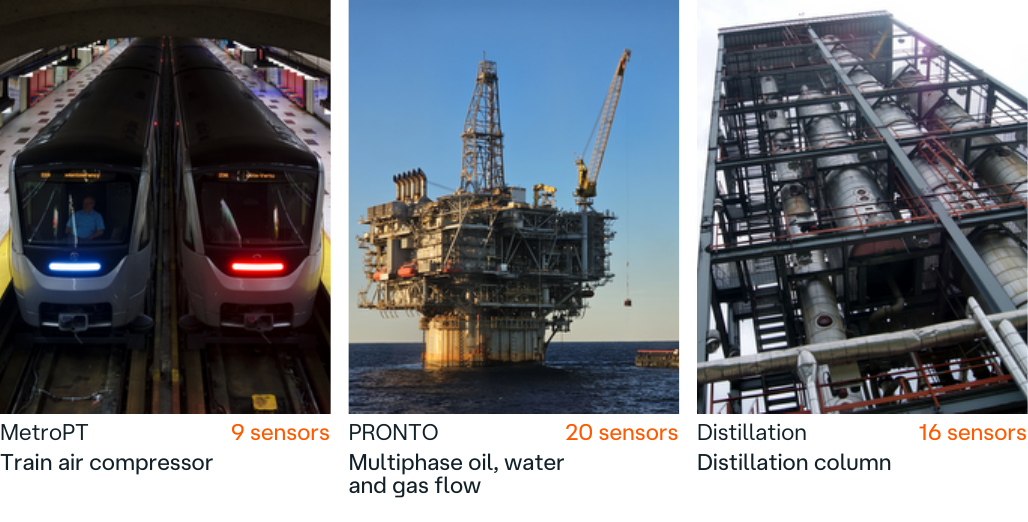}
  \caption{The three use cases: the air compressor of a metro train, multiphase oil, water and gas flow, and a
  distillation column. Photos (Wikimedia Commons): Dllu, CC BY-SA 4.0; GuavaTrain, CC0; anaxmedia, CC BY-SA 2.0.}
  \label{fig:machines}
\end{figure}

\begin{figure}[!ht]
  \centering
  \includegraphics[width=\linewidth]{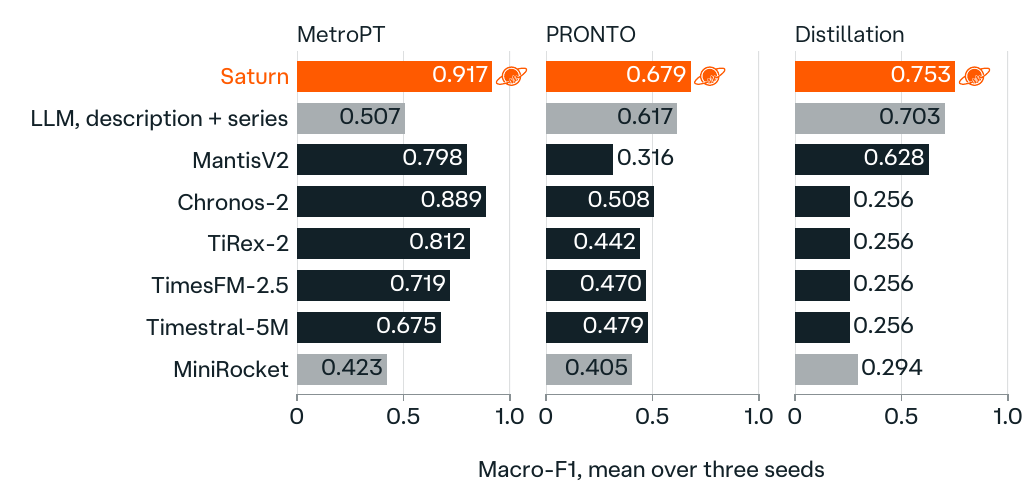}
  \caption{Sensor-type identification on three real machines, macro-F1. Every encoder is frozen under the same pool,
  head and simulated training corpus. Saturn in orange, pretrained encoders in dark grey, methods without a pretrained
  encoder in light grey.}
  \label{fig:sensor-board}
\end{figure}

A plant historian stores thousands of channels whose names are cryptic, inconsistent or missing. Knowing which
physical quantity each channel measures is the first step of every industrial deployment, and it is a direct test of
what an encoder knows about physics: from the raw signal alone, name the quantity among eleven types (temperature,
pressure, flow rate, level, position, current, voltage, power, rotational speed, torque, acceleration). We ran this
test on three open datasets recorded on real machines (\cref{fig:machines}). Saturn, pretrained only on synthetic data and kept frozen,
names their sensors better than every public time-series foundation model, including encoders 20 to 60 times its
size (\cref{fig:sensor-board}).

\paragraph{Setup.}
No real channel is labelled. For each machine, an LLM turns a written description into executable simulations; because each simulated variable explicitly represents a physical quantity, the generated traces are automatically labelled by sensor type, and these simulations provide the sole training data for the classification heads. Each encoder is frozen; on top of it we train the same per-channel attention pool and linear head on the
same simulated corpus, with 512-step windows. A sensor's type is the arg-max of its probabilities averaged over its
windows. We grade MetroPT \citep{veloso2022metropt} (9 sensors), the PRONTO multiphase-flow facility
\citep{stief2019pronto} (20) and a batch distillation column \citep{arweiler2026distillation} (16), all at
\SI{1}{Hz}, and report macro-F1 over three seeds. None of the three entered Saturn's pretraining.

\begin{table}[!ht]
\centering
\small
\caption{Sensor-type identification, macro-F1, mean (standard deviation) over three seeds; two for TiRex-2. Params
are encoder parameters. The LLM names each sensor from the machine description and one window of its values.}
\label{tab:sensor}
\begin{tabular}{lrcccc}
\toprule
Method & Params & MetroPT & PRONTO & Distillation & Mean \\
\midrule
\textbf{Saturn} & \textbf{10M} & \textbf{0.917} (0.000) & \textbf{0.679} (0.040) & \textbf{0.753} (0.064) & \textbf{0.783} \\
Mantis      & 8M      & 0.798 (0.140) & 0.316 (0.024) & 0.628 (0.018) & 0.581 \\
Chronos-2     & 119.5M  & 0.889 (0.000) & 0.508 (0.002) & 0.256 (0.000) & 0.551 \\
TiRex-2       & 82.5M   & 0.812 (0.000) & 0.442 (0.000) & 0.256 (0.000) & 0.503 \\
TimesFM-2.5   & 231M    & 0.719 (0.059) & 0.470 (0.036) & 0.256 (0.000) & 0.482 \\
Timestral-5M  & 5.2M    & 0.675 (0.128) & 0.479 (0.031) & 0.256 (0.000) & 0.470 \\
\midrule
LLM, description and series & -- & 0.507 (0.172) & 0.617 (0.072) & 0.703 (0.099) & 0.609 \\
MiniRocket & -- & 0.423 (0.031) & 0.405 (0.067) & 0.294 (0.008) & 0.374 \\
\bottomrule
\end{tabular}
\end{table}

\paragraph{Results.}
Saturn ranks first on all three machines (\cref{tab:sensor}). Its mean macro-F1 of 0.783 is $+0.20$ above the next
encoder, Mantis, and $+0.17$ above an LLM that reads also the machine description. On MetroPT its three seeds take
identical decisions and name eight of the nine sensors; the one miss is a flowmeter. The forecasting encoders are
competitive on MetroPT, but each collapses on another machine: on the distillation column Chronos-2, TiRex-2,
TimesFM-2.5 and Timestral-5M all score 0.256.

\begin{figure}[!ht]
  \centering
  \includegraphics[width=\linewidth]{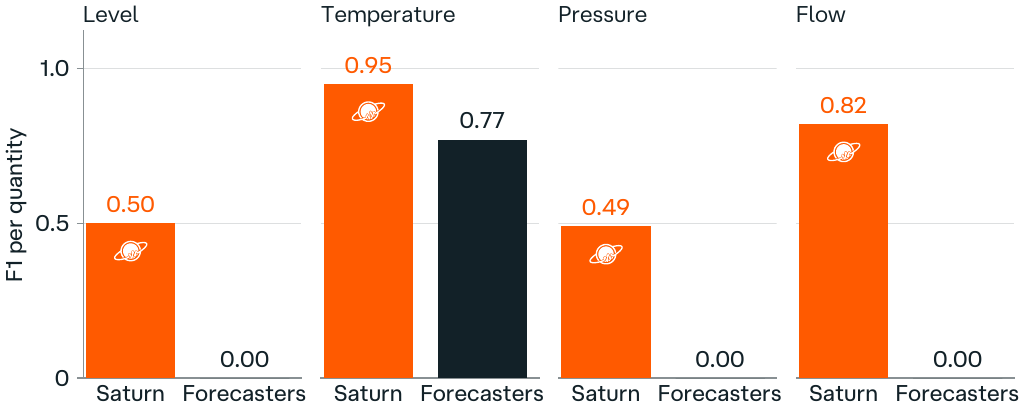}
  \caption{F1 per quantity, mean over seeds. Level is from PRONTO, the other three from the distillation column.
  Forecasters: Chronos-2, TiRex-2, TimesFM-2.5 and Timestral-5M, which score identically here. Temperature values
  follow from the macro-F1 in \cref{tab:sensor}.}
  \label{fig:sensor-quantities}
\end{figure}

\paragraph{What the encoders can read.}
The per-quantity scores locate the gap (\cref{fig:sensor-quantities}). On the distillation column the four forecasting
encoders recognise temperature and nothing else: they name no pressure sensor and no flow sensor. On PRONTO no public
encoder names a level sensor. Saturn reads all four quantities. A quantity is defined by its range and its dynamics
together: a pressure and a temperature can share a waveform, but not their scale or their response time. Forecasting
encoders normalise each window and discard its magnitude. Saturn's tokenizer embeds the mean and spread of every
patch, and its pretraining couples channels through mechanisms with state (\cref{sec:data}), so the frozen embedding
already separates physical quantities. Mantis, the only other encoder that embeds patch magnitude, is also the only
other one that reads pressure and flow on the distillation column.

\section{Beyond CAFE: frozen Saturn forecasts industrial systems on IND-Eval}
\label{app:indeval}

\begin{figure}[h!]
  \centering
  \includegraphics[width=\linewidth]{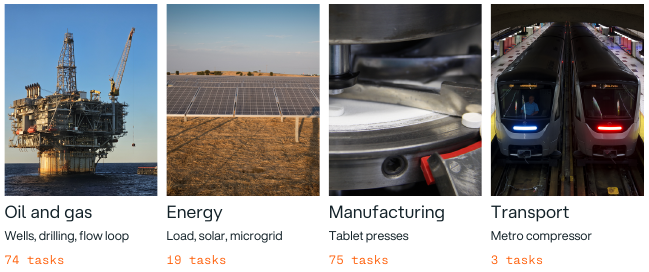}
  \caption{The four domains of IND-Eval. Oil and gas: 3W offshore wells, NEATS drilling mechanics and the PRONTO
  multiphase flow facility. Energy: electricity consumption, solar power, the Mesa del Sol microgrid and ETT
  transformers. Manufacturing: pharmaceutical tablet compression. Transport: the MetroPT-3 metro air compressor.}
  \label{fig:indeval-domains}
\end{figure}

\begin{figure}[h!]
  \centering
  \includegraphics[width=\linewidth]{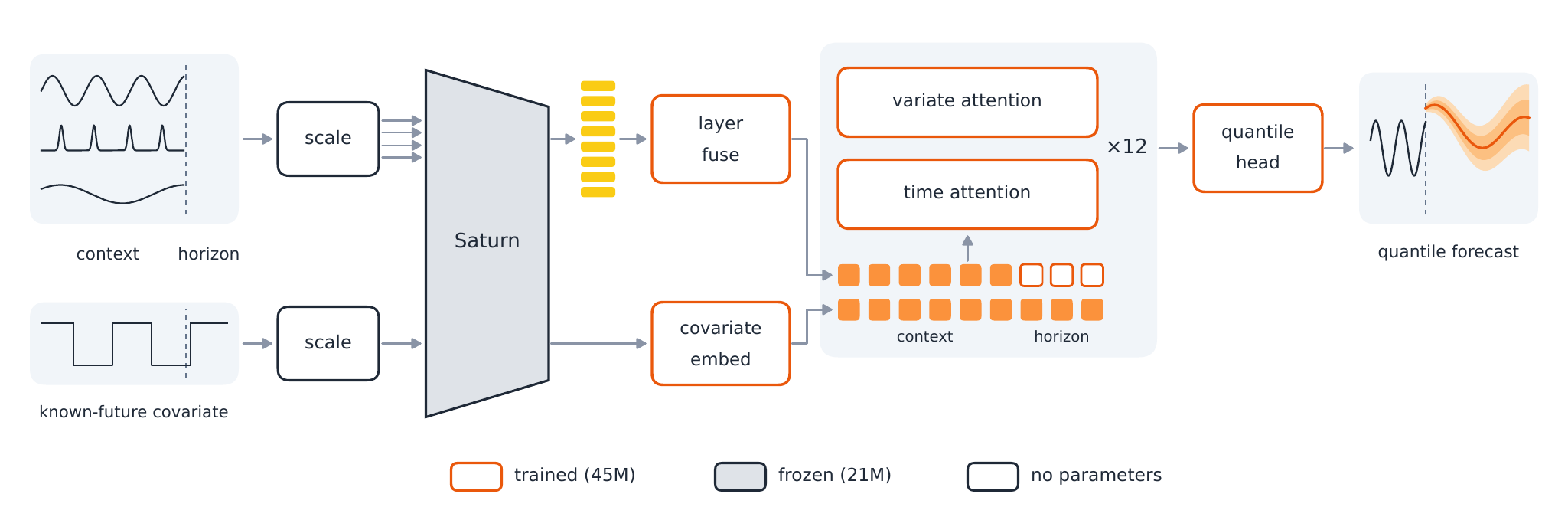}
  \caption{The forecasting head on frozen Saturn-20M. Cross-channel variate attention runs in every third block;
  covariate rows attend only to covariates. Monotone quantiles are predicted in an $\operatorname{asinh}$-scaled
  space.}
  \label{fig:indeval-head}
\end{figure}

Although Saturn is pretrained as a state encoder rather than a value forecaster, we tested whether its frozen
representation can also support zero-shot value forecasting. We evaluate on the official nine-source split of
IND-Eval \citep{indeval2026}: 187 industrial forecasting tasks spanning oil wells, drilling rigs, a multiphase
flow loop, a microgrid, electricity consumers, solar plants, transformer oil temperatures (ETT), pharmaceutical
tablet presses and a metro air compressor (\cref{fig:indeval-domains}). Keeping Saturn-20M strictly frozen, we
attached a 45.4M-parameter forecasting head (\cref{fig:indeval-head}) and trained only the head for roughly 10
hours on synthetic series from our existing data generator; neither the encoder nor the head ever sees IND-Eval.
The resulting model (66.2M parameters in total) is a competitive zero-shot industrial forecaster (\cref{tab:indeval}):
on the full 187-task benchmark it reaches 0.466 nCRPS and 0.714 nMASE, trailing the purpose-built Timestral-209M
(0.434 / 0.646), closely matching TimesFM-3 (0.473 / 0.713) and t0-gamma (0.467 / 0.694), and outperforming
strong end-to-end forecasters including Toto-2.0, TiRex-2 and Chronos-2.

\paragraph{Setup.}
The forecasting head takes representations from the frozen Saturn-20M encoder as its sole input. Each input window
(up to 4096 steps) is scaled in $\operatorname{asinh}$ space and passed through the frozen encoder at four scales  (global context, a coarse 512-step view, and 512- and 1024-step right-edge zooms), with all
eight frozen transformer layers concatenated and linearly projected into the head. A 12-layer bidirectional
transformer (width 384, 6 heads, SwiGLU, gated attention, partial RoPE) then attends across the context tokens and
one learned query per future patch, running cross-channel variate attention in every third block; a monotone
quantile head predicts 21 quantiles from which the nine deciles (0.1 to 0.9) are read out at evaluation
(\cref{fig:indeval-head}). Known-future covariates, which only PRONTO provides, pass through the same frozen encoder
over context and horizon, and covariate rows attend only to covariates in the variate blocks. The head has 45.4M
trainable parameters (66.2M total including frozen Saturn-20M) and was trained for 150k steps (153.6M channel-windows,
about 10 hours across 8 A100 GPUs) on synthetic industrial series from our generator.

\begin{table}[h!]
\centering
\small
\caption{Official nine-source IND-Eval results (187 tasks including ETT; normalised CRPS and MASE, lower is better;
seasonal naive is 1). Params report total model size; for Saturn, frozen encoder plus forecasting head.}
\label{tab:indeval}
\begin{tabular}{lrcc}
\toprule
Method & Params & nCRPS & nMASE \\
\midrule
Timestral-209M & 209M & 0.434 & 0.646 \\
\textbf{Saturn-20M (frozen) + head} & \textbf{21M + 45M} & \textbf{0.466} & \textbf{0.714} \\
t0-gamma       & 256M & 0.467 & 0.694 \\
TimesFM-3      & 331M & 0.473 & 0.713 \\
Toto-2.0       & 313M & 0.501 & 0.735 \\
TiRex-2        & 83M  & 0.537 & 0.779 \\
Chronos-2      & 120M & 0.539 & 0.755 \\
\midrule
Seasonal naive & --   & 1.000 & 1.000 \\
\bottomrule
\end{tabular}
\end{table}

\paragraph{Results.}
Across all 187 tasks and nine sources, frozen Saturn with a synthetic-trained forecasting head achieves 0.466 nCRPS
and 0.714 nMASE. While the purpose-built Timestral-209M remains strongest overall, frozen Saturn lands on par with
TimesFM-3 and t0-gamma at roughly a quarter to a fifth of their total parameter count, and lowers aggregate nCRPS
relative to Toto-2.0, TiRex-2 and Chronos-2 by 7\%, 13\% and 14\%, respectively. Even without pretraining Saturn for
value forecasting or fine-tuning its backbone, its frozen state captures enough industrial dynamics, from pressure
ramps after a well event and daily microgrid load cycles to tablet-press ejection profiles and compressor on--off
switching, to support competitive zero-shot forecasting.
\end{document}